\documentclass[10pt,twocolumn,letterpaper]{article}

\usepackage{wacv}%

\usepackage{multirow}%

\usepackage{pifont}

\usepackage{booktabs}
\usepackage{graphicx}
\usepackage{amsmath,amssymb}
\usepackage{array}
\usepackage{xcolor}
\usepackage{caption}
\graphicspath{{./}{figures/}}
\providecommand{\shiftbench}{\textit{ShiftBench}}
\definecolor{wacvblue}{rgb}{0.21,0.49,0.74}
\usepackage[pagebackref,breaklinks,colorlinks,allcolors=wacvblue]{hyperref}

\def\confName{WACV}
\def\confYear{2027}

\title{ShiftBench: A Robustness Benchmark for Industrial Visual Anomaly Detection under Distribution Shift}

\author{Farhad Nouri$^{1}$\textsuperscript{\,\ding{41}} \quad Niloufar Alipour Talemi$^{2}$ \quad Fatemeh Afghah$^{3}$ \quad Joseph Camp$^{1}$ \quad Hossein Kashiani$^{2}$\\
$^{1}$Southern Methodist University \quad $^{2}$Utah State University \quad $^{3}$Clemson University
}

\begin{document}
\maketitle
{\let\thefootnote\relax\footnotetext{\ding{41}~corresponding author: farhadn@smu.edu}}

\begin{abstract}
Industrial visual anomaly detectors are commonly trained on defect-free images acquired under controlled conditions, yet deployment can introduce changes in illumination, optics, image processing, background context, and product appearance. Such nuisance variation can resemble a defect or conceal one, whereas clean-test performance does not measure this vulnerability. This is particularly important in human-supervised inspection, where shift-induced false alarms and missed defects directly affect operator trust and downstream decisions. We introduce \textit{ShiftBench}, a large-scale benchmark for evaluating the robustness of industrial visual anomaly detection under deployment-relevant distribution shifts. \textit{ShiftBench} comprises 25{,}158 images covering 16 distribution shifts, five severity levels, and 15 industrial categories, with category-specific shift applicability and human quality control. We comprehensively evaluate representative anomaly detection methods across multiple dimensions of detection and localization performance. Experiments reveal consistent performance degradation under distribution shifts, with pixel-level localization generally more fragile than image-level detection and robustness varying considerably across shift types and object categories. Comparison with two physically captured benchmarks shows that the robustness ordering of the methods on \textit{ShiftBench} agrees with their ordering under real illumination, background and shadow changes. These findings expose critical blind spots in current methods and establish \textit{ShiftBench} as a principled benchmark for developing and evaluating reliable industrial inspection systems. \textit{ShiftBench} is available at \url{https://github.com/v-Farhad/ShiftBench}.
\end{abstract}

\section{Introduction}
\label{sec:intro}

\begin{figure}[t]
 \centering
 \vbox{\offinterlineskip
 \hbox{\includegraphics[width=218.63bp,trim=0 65.40 0 0,clip]{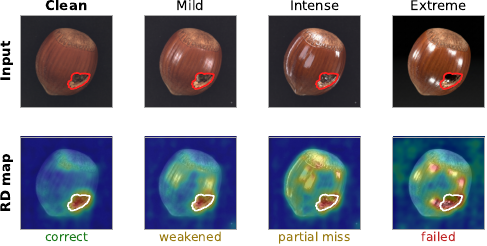}}
 \hbox{\includegraphics[width=218.63bp,trim=0 0 0 65.05,clip]{teaser_45.pdf}}}
 \caption{
 Localization under acquisition shift. Top: inputs, with the ground-truth defect outlined in red. Bottom: anomaly maps. The hazelnut, its pose and crack defect are held fixed, while only the specular intensity varies. A reverse-distillation detector ~\cite{deng2022anomalyRD} trained on clean data progressively fails to localize the crack and instead responds to shell gloss. This shows strong clean-domain performance need not survive nuisance change.}
 \label{fig:teaser}
\end{figure}

Visual anomaly detection has become a core component of modern industrial inspection because it enables defect discovery without requiring exhaustive supervision over all possible failure modes. Existing benchmarks have played a central role in advancing this field, particularly by standardizing evaluation on industrial imagery with fine-grained defect annotations
\cite{bergmann2019mvtec,wang2024real,ader}.
However, most evaluation protocols remain focused on in-distribution testing, where training and test images are collected under closely matched acquisition conditions. This setting does not fully reflect industrial deployment, where illumination, camera properties, color balance, background context, and compression may vary over time. Although these changes are not defects, they can substantially affect anomaly scores and localization quality. Since industrial defects are often small, subtle, and intertwined with surface texture, robustness to distribution shift is essential for reliable anomaly detection \cite{cao2023anomaly, liao2025robust, alipour2025disa, talemi2025style}. In human-supervised inspection, robustness failures reach the operator directly: false alarms add workload, while missed or poorly localized defects undermine the decisions made from the detector's output. Figure~\ref{fig:teaser} illustrates this challenge for anomaly localization.

This challenge has not been adequately addressed by evaluations that consider only a limited set of corruptions or a small number of product categories. In visual anomaly detection, distribution shifts may not only degrade detection performance but also obscure defects, cause benign appearance changes to be mistaken for anomalies, and alter the model's representation of normality \cite{cao2023anomaly,chen2025filter,liao2025robust, kashiani2025roads}. Although synthetic corruption benchmarks have been valuable for studying robustness in recognition \cite{hendrycks2018benchmarking}, and recent studies have examined robustness in anomaly detection \cite{cao2023anomaly,pemula2025robust,cao2025visual,liao2025robust}, existing evaluations remain limited in scope. Physically captured benchmarks provide the most direct representation of real acquisition variability: AeBAD~\cite{zhang2023aebad} varies background, illumination, and viewpoint for a single aero-engine blade category, RobustAD~\cite{pemula2025robust} covers six acquisition shifts across three products, M2AD~\cite{cao2025visual} studies coupled viewpoint-illumination variation across ten categories, and MVTec AD~2~\cite{heckler2025mvtecad2} recaptures illumination changes across eight categories. These benchmarks do not define a graded severity axis, reflecting the practical difficulty of collecting controlled physical variations at multiple intensities. Cao et al.~\cite{cao2023anomaly} evaluate four analytically defined corruptions at a single corruption level, grading severity only for contrast.

To address this gap, we introduce \textit{ShiftBench}, a large-scale robustness benchmark for industrial visual anomaly detection under diverse distribution shifts. \textit{ShiftBench} instantiates 16 distribution shifts with category-specific applicability, spanning five severity levels (subtle, mild, moderate, intense, and extreme), one drawn at random per generated image. It contains 25{,}158 newly generated defective and defect-free test images spanning photometric, optical, compression, and scene-level variations. The benchmark is constructed through a generation-and-verification pipeline that uses large language models (ChatGPT 5.2 and Gemini 3) for class-specific shift prompt generation and image generation models (Nano-Banana and Nano-Banana Pro) for shift synthesis, coupled with manual quality control and sample regeneration to preserve object identity, defect structure, and surface detail. This construction complements physically captured benchmarks by enabling broader shift diversity and systematic variation in shift intensity, with comprehensive evaluation across a broad set of anomaly detection methods within a unified setting. To determine whether the generated shifts reflect robustness behavior under real-world acquisition variability, we compare the robustness ordering of the methods on \textit{ShiftBench} with their ordering on MVTec AD~2~\cite{heckler2025mvtecad2} and RobustAD~\cite{pemula2025robust}, two benchmarks of physically captured acquisition changes. The orderings agree under real illumination, background and shadow changes, while \textit{ShiftBench} provides broader coverage of shift types and severity levels than is practical through physical data collection alone.

We organize evaluation under two complementary protocols. The \textit{shift-wise protocol} measures performance averaged across all categories and reports results for each shift type, revealing which acquisition changes most affect detection and localization. The \textit{category-wise protocol} measures performance averaged across all shifts and broken down by object or texture category, identifying which product types are most vulnerable to distributional change. Together, these protocols characterize robustness along two complementary dimensions: shift type and product category. For each evaluation measure, we report performance on clean images, performance on shifted images, and the resulting performance drop. The evaluation covers image-level detection, pixel-level localization, region-level localization, threshold reliability under shift, and an overall robustness summary. This multi-level evaluation is necessary because a method may preserve image-level detection while substantially degrading pixel-level localization, or may remain robust to some shifts while failing under others. We evaluate representative industrial anomaly detection methods spanning augmentation-based methods~\cite{zhang2024realnet,liu2023simplenet}, embedding-based methods~\cite{deng2022anomalyRD,tien2023revisitingRDPP}, reconstruction-based methods~\cite{lei2023pyramidflow,mambaad,vitad}, and hybrid methods~\cite{Unified2024}.

\begin{figure*}[t]
 \centering
 \includegraphics[width=478.92bp]{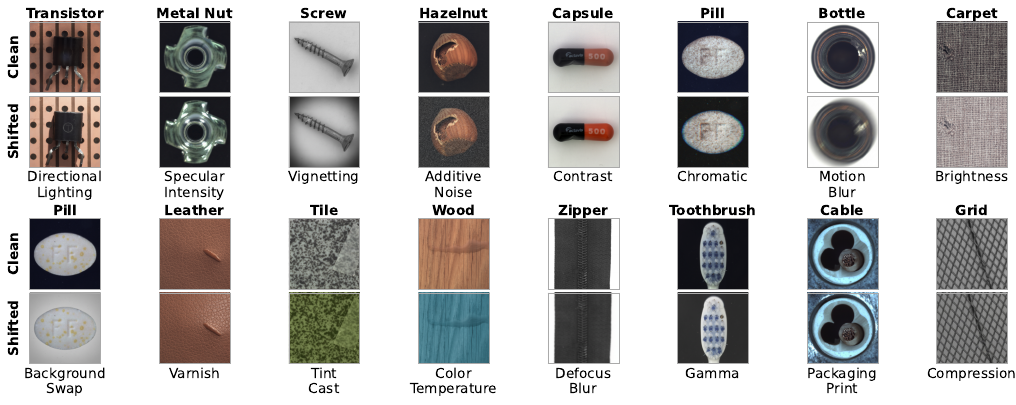}
 \caption{
 Representative examples of the 16 distribution shifts across MVTec AD
 object and texture categories. For each example, the clean image is shown above and its
 shifted counterpart is shown below. The illustrated deployment-relevant appearance changes preserve object identity, geometry, texture structure, and defect semantics.
 }
 \label{fig:ShiftBench_examples}
\end{figure*}

Experiments reveal consistent and substantial performance degradation under distribution shift across methods. Pixel-level localization and threshold reliability are generally more fragile than image-level detection, while the severity of degradation varies considerably across shift families and object categories. Our main contributions are:
\begin{itemize}
 \item \textbf{Benchmark.} We introduce \textit{ShiftBench}, a large-scale robustness benchmark for industrial visual anomaly detection under distribution shift. It comprises 25{,}158 images spanning 16 deployment-relevant shifts, five severity levels, and 15 diverse industrial categories.

 \item \textbf{Construction pipeline.} We develop a scalable pipeline combining large language models (ChatGPT 5.2 and Gemini 3) for shift prompt generation with image generation models (Nano-Banana and Nano-Banana Pro) for synthesis, coupled with manual quality control.

 \item \textbf{Evaluation framework.} We provide a systematic robustness evaluation framework with shift-wise and category-wise protocols, image-, pixel-, and region-level metrics, and eight representative methods, revealing substantial performance degradation under realistic deployment shifts and motivating robustness-aware evaluation in industrial anomaly detection.

\item \textbf{External validation with physically captured shifts.} We compare the robustness ordering of the methods on \textit{ShiftBench} with their ordering on MVTec AD~2~\cite{heckler2025mvtecad2} and RobustAD~\cite{pemula2025robust}, which physically capture objects under controlled acquisition changes. The orderings agree under real illumination, background and shadow changes.

\end{itemize}
\section{Related Work}
\vspace{-1mm}\noindent\textbf{Industrial Visual Anomaly Detection Methods.} Industrial visual anomaly detection methods can be grouped by how they represent normality and derive anomaly scores. Augmentation-based methods create synthetic abnormal features during training. SimpleNet \cite{liu2023simplenet} perturbs adapted normal features with Gaussian noise and learns a discriminator, while RealNet \cite{zhang2024realnet} uses diffusion-based anomaly synthesis. Embedding-based methods characterize normal feature distributions; PyramidalFlow \cite{lei2023pyramidflow} applies multi-scale normalizing flows to capture local and global deviations. Reconstruction-based approaches use discrepancies in reconstructed images or features. RD \cite{deng2022anomalyRD} employs reverse distillation across multi-scale teacher features, whereas ViTAD \cite{vitad} and MambaAD \cite{mambaad} use Vision Transformer and Mamba-based reconstruction architectures, respectively. Hybrid approaches combine complementary mechanisms: UniAD \cite{Unified2024} uses unified feature reconstruction with feature jittering, while RD++ \cite{tien2023revisitingRDPP} strengthens reverse distillation through compact normal representations and anomalous-signal suppression.

\vspace{1mm}\noindent\textbf{Industrial Anomaly Detection Benchmarks}. Industrial anomaly detection has advanced alongside increasingly diverse benchmarks. MVTec AD \cite{bergmann2019mvtec} established a standard evaluation setting with 5,354 images across 15 industrial categories. VisA \cite{zou2022spot} expanded the scale and complexity to 10,821 images across 12 categories, while Real-IAD \cite{wang2024real} introduced 150K images of 30 objects captured from five viewpoints. The VISION Datasets \cite{bai2023vision} further consolidated 14 industrial inspection datasets covering 44 defect types. Specialized benchmarks have extended evaluation to industrial surfaces (BTAD \cite{VTADL}), X-ray inspection (CXR-AD \cite{bai2025cxr}), subtle defects in same-sort metallic parts (HSS-IAD \cite{wang2025hss}), and multimodal 2D/3D inspection (Real-IAD D$^3$ \cite{zhu2025realiadd3}). Despite this diversity, these benchmarks primarily evaluate images acquired under controlled conditions with limited variation between training and testing environments. Consequently, robustness to deployment-time shifts remains insufficiently characterized. Our benchmark addresses this gap with several deployment-relevant distribution shifts, enabling systematic robustness evaluation under diverse acquisition and appearance variations.

\section{Distribution Shift Construction}

\vspace{-1mm}\noindent\textbf{Problem Setting and Shift Taxonomy}.
Models are trained only on clean, defect-free images and encounter the
shift only at test time, where normal and defective images are
scored. This clean-only protocol measures generalization to unseen shifts. Although the visual appearance and acquisition conditions are
altered, the inspected object, its geometry, and its anomaly semantics
remain unchanged. We define 16 distribution shifts covering photometric,
optical, compression, background, and material-related perturbations. Each
shift is defined at five severity levels, subtle, mild, moderate, intense
and extreme, and every source image is assigned one of them uniformly at
random, so each shifted test set contains exactly one image per source image
while covering the full severity range. This structured taxonomy enables
systematic assessment of model sensitivity across both shift types and
intensity, reflecting realistic acquisition variability while providing a
controlled framework for robustness benchmarking.
Figure~\ref{fig:ShiftBench_examples} shows representative examples of all
shift types. The applicable shifts and the reasons for category exclusions are listed in the \textbf{supplementary material}.

\vspace{1mm}\noindent\textbf{Prompt Generation and Class-Specific Refinement}. Prompt design begins with a template, fixed by trial and error on samples from several shifts: two evaluators inspect the resulting images and iterate on the wording until both agree. Candidate prompts for each shift type and severity level are then generated from that template using foundation models (ChatGPT 5.2 and Gemini 3) to encode the intended visual perturbations while preserving object identity and geometry. The prompts are validated on small subsets of images, checking that intensity is proportionally graded across the five severity levels; where it is not, the models are asked to strengthen or soften the whole set for that shift. A prompt set is adopted only once both evaluators agree the grading is right. A few categories need class-specific refinements, in every case because
the engine could not identify the region the shift should act on. This yields 80 prompts, five severity levels for each of the 16 shift types, in addition to three shift--category combinations (15 prompts) requiring a rewritten prompt set.

\vspace{1mm}\noindent\textbf{Generative Shift Synthesis and Human Quality Control}. Validated prompts are applied to the full dataset using a two-tier generative engine: Nano-Banana for simpler shifts such as additive noise, brightness, and chromatic changes; and Nano-Banana Pro for complex shifts such as directional lighting, specular intensity, and packaging print, and for individual categories where the smaller engine failed. The first evaluator screens every generated image to verify that (i) the intended shift is accurately realized at the assigned severity level; (ii) the defect itself is unchanged, so the original ground-truth mask still applies; (iii) the object's scale and framing are unchanged; (iv) the object is the same instance and no part of it is missing; and (v) no unintended perturbation is present. An image is accepted only if all five are satisfied; the second evaluator independently re-checks a random sample of the accepted images against the same criteria, and either evaluator may discard an image on their own, without consultation. Samples failing these criteria are regenerated. With Nano-Banana, photometric shifts required at least a second attempt for 15\% of images, optical shifts for 22\%, and shifts that alter scene structure for 29\%; individual shifts range from 6\% for
tint cast to 33\% for motion blur. Nano-Banana Pro rarely required regeneration. A quantitative check against the source images finds that the inherited masks of 96.9\% of generated anomalous images remain aligned to within 0.4\% of the image dimension, including 99.5\% for packaging print and 99.1\% for background swap; within the mask, the median Pearson correlation with the original defect is 0.98 (Table~S1). The \textbf{supplementary material} documents the construction pipeline in full, including its failure modes and limitations.

\vspace{1mm}\noindent\textbf{Dataset Organization and Statistics}. \textit{ShiftBench} contains 25{,}158 generated test images spanning 15 industrial object and texture categories, 16 shift types, and five severity levels. Only the 25{,}158 test images are generated; the 52{,}264 training entries reuse the 3{,}629 unchanged MVTec AD training images across the 217 applicable shift and category combinations. We will publicly release \textit{ShiftBench} with its license and metadata. The metadata will link each generated image to its source through the original image ID, category, shift type, severity level, and generation prompt. Table~\ref{tab:dataset_statistics_combined} summarizes the distribution of images across shifts, severity levels, and categories.

\begin{table}[t]
\centering
\setlength{\tabcolsep}{2pt}
\renewcommand{\arraystretch}{0.82}
\caption{Dataset statistics. Left: distribution of the generated test images across shift types and severity levels. Right: number of training and testing images per MVTec category across all shifts; the training images are inherited unchanged from MVTec AD.}\vspace{-3mm}
\label{tab:dataset_statistics_combined}
\resizebox{\columnwidth}{!}{%
\begin{tabular}{lccccc@{\hspace{3mm}}lcc}
\toprule
\multicolumn{6}{c}{\textbf{Shift and Severity (Test Set)}}
& \multicolumn{3}{c}{\textbf{Category Coverage}} \\
\cmidrule(lr){1-6} \cmidrule(lr){7-9}
\textbf{Shift Type} & \textbf{Sub.} & \textbf{Mild} & \textbf{Mod.} & \textbf{Int.} & \textbf{Ext.}
& \textbf{Category} & \textbf{Training} & \textbf{Testing} \\
\midrule
Additive Noise & 315 & 341 & 373 & 383 & 313 & bottle & 3,344 & 1,328 \\
Background Swap & 251 & 208 & 285 & 200 & 266 & cable & 3,584 & 2,400 \\
Brightness & 340 & 322 & 348 & 336 & 379 & capsule & 3,504 & 2,112 \\
Chromatic Aberration & 339 & 358 & 368 & 349 & 311 & carpet & 3,080 & 1,287 \\
Color Temperature & 337 & 310 & 342 & 389 & 347 & grid & 3,168 & 936 \\
Contrast & 303 & 368 & 362 & 349 & 343 & hazelnut & 5,865 & 1,650 \\
Defocus Blur & 367 & 346 & 347 & 329 & 336 & leather & 3,185 & 1,612 \\
Directional Lighting & 225 & 227 & 195 & 223 & 189 & metal nut & 3,300 & 1,725 \\
Gamma Correction & 332 & 384 & 370 & 335 & 304 & pill & 4,005 & 2,505 \\
Image Compression & 363 & 334 & 345 & 349 & 334 & screw & 5,120 & 2,560 \\
Motion Blur & 318 & 356 & 322 & 352 & 377 & tile & 2,990 & 1,521 \\
Packaging Print & 236 & 250 & 249 & 234 & 241 & toothbrush & 900 & 630 \\
Specular Intensity & 312 & 318 & 339 & 333 & 306 & transistor & 3,408 & 1,600 \\
Tint Cast & 361 & 346 & 349 & 338 & 331 & wood & 3,211 & 1,027 \\
Varnish Appearance & 294 & 306 & 337 & 311 & 282 & zipper & 3,600 & 2,265 \\
Vignetting & 226 & 256 & 287 & 270 & 252 & \textbf{Total} & \textbf{52,264} & \textbf{25,158} \\
\bottomrule
\end{tabular}%
}
\end{table}

\begin{table*}[t]
\centering
\scriptsize
\setlength{\tabcolsep}{2.5pt}
\renewcommand{\arraystretch}{0.88}
\caption{Overall benchmark results. \textit{C}, \textit{S}, and \textit{D} denote clean setting, shifted domains, and average performance drop, respectively. The mF$_1$-max (clean $\tau$) column reuses, for every shifted domain, the per-category threshold $\tau$ that maximizes pixel F$_1$ on the clean set; its clean value therefore coincides with pixel mF$_1$-max by construction. Best in bold, second best underlined; drops unranked.}
\label{tab:overall_model_comparison}\vspace{-3mm}
\resizebox{\textwidth}{!}{%
\begin{tabular}{lccccccccccccccccccccccccccc}
\toprule
\multirow{3}{*}{Method}
& \multicolumn{9}{c}{Image-level}
& \multicolumn{12}{c}{Pixel-level}
& \multicolumn{3}{c}{\multirow{2}{*}{mAU-PRO}}
& \multicolumn{3}{c}{\multirow{2}{*}{mAD}} \\
\cmidrule(lr){2-10} \cmidrule(lr){11-22}
& \multicolumn{3}{c}{mAU-ROC}
& \multicolumn{3}{c}{mAP}
& \multicolumn{3}{c}{mF$_1$-max}
& \multicolumn{3}{c}{mAU-ROC}
& \multicolumn{3}{c}{mAP}
& \multicolumn{3}{c}{mF$_1$-max}
& \multicolumn{3}{c}{mF$_1$-max (clean $\tau$)}
& \multicolumn{3}{c}{}
& \multicolumn{3}{c}{} \\
\cmidrule(lr){2-4} \cmidrule(lr){5-7} \cmidrule(lr){8-10}
\cmidrule(lr){11-13} \cmidrule(lr){14-16} \cmidrule(lr){17-19}
\cmidrule(lr){20-22} \cmidrule(lr){23-25} \cmidrule(lr){26-28}
& C & S & D & C & S & D & C & S & D
& C & S & D & C & S & D & C & S & D
& C & S & D & C & S & D & C & S & D \\
\midrule
PyramidalFlow~\cite{lei2023pyramidflow}
& 72.4 & 52.9 & 19.5 & 86.9 & 74.7 & 12.2 & 86.1 & 84.3 & 01.8
& 82.0 & 52.5 & 29.5 & 20.9 & 05.1 & 15.8 & 23.6 & 07.8 & 15.8
& 23.6 & 09.3 & 14.3 & 52.2 & 16.7 & 35.5 & 60.6 & 42.0 & 18.6 \\

MambaAD~\cite{mambaad}
& \underline{97.8} & \textbf{90.3} & 07.5 & \textbf{99.3} & \textbf{95.6} & 03.7 & \textbf{97.5} & \textbf{94.2} & 03.3
& \underline{97.4} & \textbf{93.8} & 03.6 & \textbf{55.4} & \textbf{40.9} & 14.5 & \underline{57.9} & \textbf{45.3} & 12.6
& \underline{57.9} & \textbf{41.3} & 16.6 & \textbf{93.5} & \textbf{83.6} & 09.9 & \textbf{85.5} & \textbf{77.7} & 07.8 \\

RD~\cite{deng2022anomalyRD}
& 95.8 & 84.1 & 11.7 & \underline{97.5} & 91.5 & 06.0 & 96.4 & 91.5 & 04.9
& 96.2 & 91.4 & 04.8 & \underline{51.4} & 31.9 & 19.5 & 55.8 & 38.6 & 17.2
& 55.8 & 32.4 & 23.4 & 92.4 & 80.2 & 12.2 & \underline{83.7} & 72.7 & 11.0 \\

RD++~\cite{tien2023revisitingRDPP}
& 96.0 & 82.1 & 13.9 & 97.1 & 89.9 & 07.2 & \underline{96.5} & 91.2 & 05.3
& 97.2 & 90.6 & 06.6 & 50.6 & 29.2 & 21.4 & 55.5 & 35.8 & 19.7
& 55.5 & 29.2 & 26.3 & \underline{92.7} & 74.5 & 18.2 & \underline{83.7} & 70.5 & 13.2 \\

RealNet~\cite{zhang2024realnet}
& 83.6 & 66.8 & 16.8 & 93.9 & 81.9 & 12.0 & 89.3 & 86.3 & 03.0
& 72.9 & 69.4 & 03.5 & 42.7 & 16.2 & 26.5 & 39.4 & 21.5 & 17.9
& 39.4 & 20.2 & 19.2 & 55.2 & 45.8 & 09.4 & 68.1 & 55.4 & 12.7 \\

SimpleNet~\cite{liu2023simplenet}
& 85.2 & 70.8 & 14.4 & 93.1 & 84.5 & 08.6 & 89.9 & 86.6 & 03.3
& 87.4 & 79.9 & 07.5 & 34.2 & 17.0 & 17.2 & 37.5 & 22.5 & 15.0
& 37.5 & 19.2 & 18.3 & 70.3 & 52.2 & 18.1 & 71.1 & 59.1 & 12.0 \\

UniAD~\cite{Unified2024}
& 92.5 & \underline{87.1} & 05.4 & 97.3 & \underline{94.6} & 02.7 & 95.3 & \underline{92.8} & 02.5
& 95.8 & \underline{93.4} & 02.4 & 42.8 & \underline{35.8} & 07.0 & 48.1 & \underline{41.1} & 07.0
& 48.1 & \underline{39.0} & 09.1 & 89.2 & \underline{82.2} & 07.0 & 80.2 & \underline{75.3} & 04.9 \\

ViTAD~\cite{vitad}
& \textbf{98.4} & 83.0 & 15.4 & \textbf{99.3} & 90.8 & 08.5 & \textbf{97.5} & 91.1 & 06.4
& \textbf{97.6} & 89.8 & 07.8 & \textbf{55.4} & 31.2 & 24.2 & \textbf{58.6} & 36.8 & 21.8
& \textbf{58.6} & 29.0 & 29.6 & 91.8 & 70.6 & 21.2 & \textbf{85.5} & 70.5 & 15.0 \\
\bottomrule
\end{tabular}%
}
\vspace{0.5mm}

\end{table*}

\section{Evaluation Protocol}
\label{sec:protocol}

\vspace{-1mm}\noindent\textbf{Evaluation Setup}. We benchmark a diverse set of industrial anomaly detection methods, including PyramidalFlow \cite{lei2023pyramidflow}, MambaAD \cite{mambaad}, RD \cite{deng2022anomalyRD}, RD++ \cite{tien2023revisitingRDPP}, RealNet \cite{zhang2024realnet}, SimpleNet \cite{liu2023simplenet}, UniAD \cite{Unified2024}, and ViTAD \cite{vitad}. Each method is evaluated on the clean test set, which serves as the reference domain, and on 16 shifted domains, each spanning the full severity range. All models are trained exclusively on the clean MVTec AD training set for 100 epochs, and results are reported using the final-epoch checkpoint. We adopt a common preprocessing pipeline for image resizing and normalization. To ensure implementation consistency, all methods are trained and evaluated within the ADer codebase~\cite{ader} using the method-specific configurations provided by the library. Experiments are implemented in PyTorch~2.1.2 with CUDA~11.8 and conducted on a single NVIDIA A100 GPU with 80\,GB of memory.

\begin{table*}[t]
\centering
\setlength{\tabcolsep}{2.5pt}
\renewcommand{\arraystretch}{0.88}
\caption{Shift-wise robustness results averaged across categories. The left block reports image-level anomaly detection using mAU-ROC, and the right block reports anomaly localization using mAU-PRO. Each entry is the unweighted mean over the categories for which that shift was generated; categories are not weighted by image count. Best in bold, second best underlined.}
\label{tab:shiftwise_detection_localization}\vspace{-3mm}
\resizebox{\textwidth}{!}{\scriptsize%
\begin{tabular}{lcccccccccccccccc}
\toprule
\multirow{2}{*}{Shift}
& \multicolumn{8}{c}{Image-level Detection (mAU-ROC)}
& \multicolumn{8}{c}{Anomaly Localization (mAU-PRO)} \\
\cmidrule(r){2-9} \cmidrule(r){10-17}

& PyrFlow & Mamba & RD & RD++ & RealNet & SimNet & UniAD & ViTAD
& PyrFlow & Mamba & RD & RD++ & RealNet & SimNet & UniAD & ViTAD \\
\midrule
Additive Noise & 52.5 & \underline{84.1} & 79.0 & 67.8 & 67.5 & 66.4 & \textbf{87.2} & 72.1 & 18.7 & 70.4 & \underline{71.1} & 41.6 & 46.5 & 43.3 & \textbf{79.9} & 45.3 \\
Background Swap & 55.0 & \textbf{93.1} & \underline{83.6} & 80.1 & 57.2 & 67.4 & 81.4 & 82.3 & 10.8 & \textbf{86.2} & \underline{83.1} & 75.6 & 35.1 & 49.8 & 78.7 & 67.0 \\
Brightness & 49.1 & \textbf{95.6} & 89.0 & 88.5 & 65.0 & 74.5 & \underline{91.0} & 86.8 & 14.5 & \textbf{90.6} & \underline{88.8} & 85.8 & 46.3 & 58.5 & 87.4 & 79.3 \\
Chromatic Aberration & 52.6 & \textbf{89.5} & 78.9 & 78.3 & 70.5 & 68.5 & \underline{88.4} & 81.2 & 17.4 & \textbf{85.2} & 75.6 & 73.6 & 53.8 & 50.2 & \underline{83.8} & 72.2 \\
Color Temperature & 49.1 & \textbf{97.1} & 90.8 & 91.4 & 64.8 & 68.7 & 92.2 & \underline{92.6} & 14.6 & \textbf{91.8} & 86.4 & 85.7 & 45.9 & 49.4 & \underline{87.9} & 83.9 \\
Contrast & 51.2 & \textbf{96.8} & 91.1 & 90.7 & 73.8 & 76.0 & 92.8 & \underline{95.0} & 15.0 & \textbf{91.0} & 86.2 & 82.3 & 48.0 & 60.5 & \underline{87.5} & 83.5 \\
Defocus Blur & 55.8 & \textbf{96.0} & 91.8 & 90.3 & 75.4 & 73.2 & 91.0 & \underline{92.2} & 15.8 & \textbf{88.9} & 86.1 & 81.5 & 47.4 & 56.6 & \underline{86.8} & 81.3 \\
Directional Lighting & 52.6 & \textbf{74.6} & \textbf{74.6} & 71.3 & 61.4 & 65.2 & \underline{74.0} & 72.5 & 14.2 & \underline{72.0} & \textbf{74.4} & 70.2 & 42.5 & 50.4 & 69.4 & 62.4 \\
Gamma Correction & 50.3 & \textbf{96.4} & 91.5 & 90.8 & 66.5 & 77.8 & \underline{92.3} & 91.7 & 16.1 & \textbf{91.3} & \underline{89.1} & 87.3 & 46.2 & 60.2 & 88.1 & 82.6 \\
Image Compression & 62.6 & \textbf{89.6} & 81.7 & 80.0 & 76.9 & 74.9 & \underline{89.2} & 83.8 & 16.5 & \underline{79.2} & 69.8 & 66.3 & 55.4 & 48.5 & \textbf{83.7} & 66.6 \\
Motion Blur & 54.0 & \textbf{92.7} & 85.2 & 84.0 & 77.3 & 72.2 & \underline{89.4} & 81.9 & 17.4 & \textbf{86.7} & 81.4 & 76.4 & 51.1 & 56.8 & \underline{84.1} & 66.6 \\
Packaging Print & 52.1 & \textbf{73.7} & 72.1 & 66.4 & 55.6 & 63.4 & \underline{73.6} & 61.5 & 11.1 & 61.7 & \textbf{66.2} & 52.8 & 30.7 & 42.3 & \underline{63.6} & 38.7 \\
Specular Intensity & 53.3 & \textbf{87.9} & 78.7 & 76.7 & 60.6 & 71.8 & \underline{84.5} & 80.3 & 34.6 & \textbf{86.6} & 81.1 & 79.0 & 55.6 & 62.3 & \underline{84.5} & 78.6 \\
Tint Cast & 49.9 & \textbf{96.4} & 87.1 & 87.7 & 63.4 & 64.7 & \underline{91.0} & 89.7 & 16.7 & \textbf{90.5} & 81.1 & 80.4 & 44.5 & 36.7 & \underline{87.6} & 81.9 \\
Varnish Appearance & 57.3 & \underline{88.6} & \textbf{89.1} & 86.6 & 68.9 & 76.5 & 85.9 & 85.8 & 21.4 & \textbf{87.0} & \underline{84.5} & 84.4 & 49.4 & 65.9 & 83.8 & 81.3 \\
Vignetting & 48.7 & \textbf{92.8} & 82.0 & 83.5 & 64.5 & 71.4 & \underline{88.8} & 78.3 & 12.3 & 77.8 & \textbf{78.3} & 69.0 & 33.9 & 43.8 & \underline{78.2} & 58.8 \\
\bottomrule
\end{tabular}%
}

\vspace{2mm}

{
\centering
\scriptsize
\setlength{\tabcolsep}{3pt}
\renewcommand{\arraystretch}{0.88}
\caption{Category-wise image-level anomaly detection comparison. The metric is mAU-ROC. Each shifted entry is the unweighted mean over the shifts generated for that category. Best in bold, second best underlined; drops unranked.}\vspace{-3mm}
\label{tab:categorywise_detection}
\resizebox{\textwidth}{!}{%
\begin{tabular}{lcccccccccccccccccccccccc}
\toprule
\multirow{2}{*}{Category}
& \multicolumn{3}{c}{PyrFlow~\cite{lei2023pyramidflow}}
& \multicolumn{3}{c}{MambaAD~\cite{mambaad}}
& \multicolumn{3}{c}{RD~\cite{deng2022anomalyRD}}
& \multicolumn{3}{c}{RD++~\cite{tien2023revisitingRDPP}}
& \multicolumn{3}{c}{RealNet~\cite{zhang2024realnet}}
& \multicolumn{3}{c}{SimNet~\cite{liu2023simplenet}}
& \multicolumn{3}{c}{UniAD~\cite{Unified2024}}
& \multicolumn{3}{c}{ViTAD~\cite{vitad}} \\
\cmidrule(lr){2-4}
\cmidrule(lr){5-7}
\cmidrule(lr){8-10}
\cmidrule(lr){11-13}
\cmidrule(lr){14-16}
\cmidrule(lr){17-19}
\cmidrule(lr){20-22}
\cmidrule(lr){23-25}
& C & S & D & C & S & D & C & S & D & C & S & D & C & S & D & C & S & D & C & S & D & C & S & D \\
\midrule
Bottle & 76.0 & 46.9 & 29.1 & \textbf{100.0} & \underline{93.8} & 06.2 & \underline{99.7} & 87.2 & 12.5 & \textbf{100.0} & 86.8 & 13.2 & 96.2 & 72.9 & 23.3 & 98.4 & 70.7 & 27.7 & 99.4 & \textbf{94.3} & 05.1 & \textbf{100.0} & 89.7 & 10.3 \\
Cable & 59.2 & 55.2 & 04.0 & \textbf{98.4} & \textbf{93.5} & 04.9 & 87.5 & 80.3 & 07.2 & 92.5 & 82.5 & 10.0 & 72.5 & 58.9 & 13.6 & 82.4 & 69.8 & 12.6 & 93.3 & \underline{89.2} & 04.1 & \underline{98.3} & 86.7 & 11.6 \\
Capsule & 54.8 & 53.7 & 01.1 & 92.3 & \textbf{76.0} & 16.3 & \underline{97.7} & \underline{75.1} & 22.6 & \textbf{97.8} & 72.0 & 25.8 & 60.5 & 53.8 & 06.7 & 73.4 & 60.5 & 12.9 & 72.2 & 65.2 & 07.0 & 95.5 & 71.2 & 24.3 \\
Carpet & 59.0 & 50.5 & 08.5 & \textbf{99.8} & \underline{98.4} & 01.4 & 98.5 & 96.2 & 02.3 & 97.8 & 94.3 & 03.5 & 88.8 & 73.9 & 14.9 & 95.4 & 86.4 & 09.0 & \textbf{99.8} & \textbf{99.2} & 00.6 & \underline{99.5} & 95.4 & 04.1 \\
Grid & 70.7 & 53.4 & 17.3 & \textbf{100.0} & \underline{96.5} & 03.5 & 68.5 & 69.0 & -00.5 & 99.2 & 87.3 & 11.9 & 76.2 & 65.5 & 10.7 & 58.7 & 58.0 & 00.7 & 99.0 & \textbf{96.9} & 02.1 & \underline{99.6} & 85.8 & 13.8 \\
Hazelnut & 95.6 & 53.4 & 42.2 & \textbf{100.0} & \underline{93.4} & 06.6 & \textbf{100.0} & 93.2 & 06.8 & 75.4 & 77.5 & -02.1 & 97.0 & 71.4 & 25.6 & 97.8 & 77.3 & 20.5 & \underline{99.5} & \textbf{96.8} & 02.7 & \textbf{100.0} & 85.7 & 14.3 \\
Leather & 66.0 & 45.3 & 20.7 & \textbf{100.0} & \underline{99.2} & 00.8 & \textbf{100.0} & 94.7 & 05.3 & \textbf{100.0} & 90.8 & 09.2 & 89.7 & 71.2 & 18.5 & \underline{98.4} & 89.5 & 08.9 & \textbf{100.0} & \textbf{99.5} & 00.5 & \textbf{100.0} & 95.7 & 04.3 \\
Metal Nut & 65.1 & 51.5 & 13.6 & \underline{99.8} & \textbf{93.3} & 06.5 & 99.7 & 87.5 & 12.2 & \textbf{100.0} & 87.2 & 12.8 & 90.0 & 69.6 & 20.4 & 88.8 & 67.1 & 21.7 & 97.7 & \underline{93.0} & 04.7 & 99.7 & 85.6 & 14.1 \\
Pill & 60.7 & 49.1 & 11.6 & 94.2 & \textbf{78.1} & 16.1 & \textbf{97.9} & \underline{69.9} & 28.0 & \underline{97.5} & 65.4 & 32.1 & 64.5 & 56.4 & 08.1 & 79.1 & 56.7 & 22.4 & 74.4 & 66.8 & 07.6 & 97.0 & 68.0 & 29.0 \\
Screw & 70.4 & 53.1 & 17.3 & \underline{92.7} & \underline{78.2} & 14.5 & \textbf{98.3} & \textbf{78.8} & 19.5 & 90.9 & 72.7 & 18.2 & 92.0 & 61.1 & 30.9 & 59.8 & 56.3 & 03.5 & 87.2 & 76.4 & 10.8 & 91.3 & 68.0 & 23.3 \\
Tile & 82.4 & 50.4 & 32.0 & 96.9 & \underline{95.9} & 01.0 & \underline{99.7} & 93.6 & 06.1 & \textbf{100.0} & 95.5 & 04.5 & \textbf{100.0} & 90.5 & 09.5 & 96.1 & 84.5 & 11.6 & 96.9 & 95.5 & 01.4 & \textbf{100.0} & \textbf{96.1} & 03.9 \\
Toothbrush & 91.1 & 63.8 & 27.3 & 96.4 & \textbf{93.5} & 02.9 & \underline{96.9} & \underline{92.8} & 04.1 & 95.6 & 90.1 & 05.5 & 74.4 & 64.7 & 09.7 & 88.6 & 80.6 & 08.0 & 83.9 & 83.0 & 00.9 & \textbf{100.0} & 90.2 & 09.8 \\
Transistor & 56.2 & 61.0 & -04.8 & \textbf{100.0} & \textbf{96.6} & 03.4 & 93.9 & 84.2 & 09.7 & 94.9 & 84.3 & 10.6 & 88.6 & 69.4 & 19.2 & 76.1 & 65.5 & 10.6 & \underline{99.1} & \underline{96.1} & 03.0 & 97.8 & 79.8 & 18.0 \\
Wood & 93.2 & 52.5 & 40.7 & 98.5 & \textbf{97.7} & 00.8 & \textbf{99.6} & 95.2 & 04.4 & \underline{99.2} & 92.7 & 06.5 & 84.0 & 79.1 & 04.9 & 97.3 & 89.0 & 08.3 & 98.2 & \underline{97.2} & 01.0 & 98.8 & 92.7 & 06.1 \\
Zipper & 86.1 & 51.0 & 35.1 & 98.0 & \textbf{88.2} & 09.8 & \textbf{99.6} & 78.1 & 21.5 & \underline{99.3} & 72.2 & 27.1 & 80.0 & 62.0 & 18.0 & 87.4 & 65.2 & 22.2 & 87.3 & \underline{78.5} & 08.8 & 97.8 & 76.4 & 21.4 \\
\bottomrule
\end{tabular}%
}
\vspace{0.5mm}

}
\end{table*}

\vspace{1mm}\noindent\textbf{Metrics and Robustness Aggregation}. We evaluate anomaly detection performance at complementary image, pixel, and region levels. At the image level, each test image is assigned an anomaly score and evaluated as a binary normal-versus-anomalous prediction. We report mean Area Under the Receiver Operating Characteristic curve ($\operatorname{mAUROC}$), mean Average Precision ($\operatorname{mAP}$), and maximum mean F$_1$ score ($\operatorname{mF}_{1}\text{-max}$). Image-level $\operatorname{mAUROC}$ measures the ranking quality between normal and anomalous images across all decision thresholds, while image-level $\operatorname{mAP}$ summarizes precision-recall behavior and is especially informative under class imbalance. Image-level $\operatorname{mF}_{1}\text{-max}$ reports the best achievable F$_1$ score over all thresholds, reflecting the optimal balance between precision and recall for image-level anomaly detection.

At the pixel level, the same three metrics are computed over anomaly score maps rather than image scores. Each re-selects its operating point on every domain, which flatters robustness: a detector that loses calibration under shift is silently re-calibrated before scoring. We therefore add $\operatorname{mF}_{1}\text{-max}$ (clean $\tau$): the per-category threshold maximizing pixel $\operatorname{F}_{1}$ on clean data, reused on every shifted domain in raw score space so per-evaluation normalization cannot rescale it. Its clean value coincides with pixel $\operatorname{mF}_{1}\text{-max}$ by construction, so the two differ only in whether the threshold is allowed to move. We further report mean Area Under the Per-Region-Overlap curve ($\operatorname{mAU\text{-}PRO}$), which scores localization per connected component, measuring how well each ground-truth region is covered as the threshold varies. Unlike pixel-wise metrics, it is not dominated by large normal background regions.

Following prior multi-class anomaly detection protocols, we also report the mean anomaly detection score ($\operatorname{mAD}$), the average of seven core metrics: image-level $\operatorname{mAUROC}$, $\operatorname{mAP}$, and $\operatorname{mF}_{1}\text{-max}$; pixel-level $\operatorname{mAUROC}$, $\operatorname{mAP}$, and $\operatorname{mF}_{1}\text{-max}$; and region-level $\operatorname{mAU\text{-}PRO}$. We report each metric using three values: clean-domain performance ($\mathrm{C}$), shifted-domain performance ($\mathrm{S}$), and the average performance drop ($\mathrm{D}$). The drop is computed as the difference between clean and shifted performance,
averaged over categories, shifted domains and severity levels. That average
hides where the loss falls, so we also report the same values per shift and per
category.

\begin{table*}[t]
\centering
\scriptsize
\setlength{\tabcolsep}{3pt}
\renewcommand{\arraystretch}{0.85}
\caption{Category-wise anomaly localization comparison. The metric is mAU-PRO. Each shifted entry is the unweighted mean over the shifts generated for that category. Best in bold, second best underlined; drops unranked.}\vspace{-3mm}
\label{tab:categorywise_segmentation}
\resizebox{\textwidth}{!}{%
\begin{tabular}{lcccccccccccccccccccccccc}
\toprule
\multirow{2}{*}{Category}
& \multicolumn{3}{c}{PyrFlow~\cite{lei2023pyramidflow}}
& \multicolumn{3}{c}{MambaAD~\cite{mambaad}}
& \multicolumn{3}{c}{RD~\cite{deng2022anomalyRD}}
& \multicolumn{3}{c}{RD++~\cite{tien2023revisitingRDPP}}
& \multicolumn{3}{c}{RealNet~\cite{zhang2024realnet}}
& \multicolumn{3}{c}{SimNet~\cite{liu2023simplenet}}
& \multicolumn{3}{c}{UniAD~\cite{Unified2024}}
& \multicolumn{3}{c}{ViTAD~\cite{vitad}} \\
\cmidrule(lr){2-4}
\cmidrule(lr){5-7}
\cmidrule(lr){8-10}
\cmidrule(lr){11-13}
\cmidrule(lr){14-16}
\cmidrule(lr){17-19}
\cmidrule(lr){20-22}
\cmidrule(lr){23-25}
& C & S & D & C & S & D & C & S & D & C & S & D & C & S & D & C & S & D & C & S & D & C & S & D \\
\midrule
Bottle & 40.3 & 17.7 & 22.6 & \textbf{96.4} & \textbf{88.5} & 07.9 & 94.9 & 77.9 & 17.0 & 94.7 & 76.9 & 17.8 & 59.5 & 49.3 & 10.2 & 75.3 & 43.0 & 32.3 & \underline{95.2} & \underline{86.9} & 08.3 & 94.9 & 80.4 & 14.5 \\
Cable & 33.6 & 20.8 & 12.8 & \underline{89.2} & \textbf{84.1} & 05.1 & 78.9 & 69.3 & 09.6 & 85.6 & 72.1 & 13.5 & 40.4 & 33.7 & 06.7 & 68.7 & 48.6 & 20.1 & 84.7 & \underline{80.0} & 04.7 & \textbf{89.8} & 76.1 & 13.7 \\
Capsule & 59.3 & 17.3 & 42.0 & 92.9 & 68.0 & 24.9 & \textbf{96.1} & \textbf{76.8} & 19.3 & \underline{95.6} & 64.1 & 31.5 & 18.5 & 29.9 & -11.4 & 84.2 & 60.9 & 23.3 & 87.1 & \underline{73.4} & 13.7 & 92.6 & 59.2 & 33.4 \\
Carpet & 58.6 & 15.5 & 43.1 & \textbf{97.5} & \textbf{95.9} & 01.6 & \underline{96.2} & 92.8 & 03.4 & 94.7 & 86.8 & 07.9 & 79.5 & 64.9 & 14.6 & 88.9 & 71.2 & 17.7 & 95.9 & \underline{94.4} & 01.5 & 94.3 & 86.7 & 07.6 \\
Grid & 66.4 & 21.4 & 45.0 & \underline{96.9} & \textbf{91.9} & 05.0 & \textbf{97.1} & \underline{89.0} & 08.1 & 96.6 & 78.1 & 18.5 & 56.2 & 35.8 & 20.4 & 10.2 & 11.7 & -01.5 & 89.3 & 87.6 & 01.7 & 95.7 & 73.3 & 22.4 \\
Hazelnut & 86.0 & 12.0 & 74.0 & 95.3 & 91.1 & 04.2 & \textbf{96.4} & \textbf{91.8} & 04.6 & \underline{95.5} & 87.6 & 07.9 & 78.7 & 61.9 & 16.8 & 87.2 & 71.9 & 15.3 & 93.9 & \underline{91.4} & 02.5 & \underline{95.5} & 83.3 & 12.2 \\
Leather & 65.3 & 16.6 & 48.7 & \textbf{98.7} & \underline{97.6} & 01.1 & 98.2 & 93.0 & 05.2 & 97.7 & 84.0 & 13.7 & 69.3 & 49.7 & 19.6 & 95.0 & 81.5 & 13.5 & \underline{98.3} & \textbf{97.7} & 00.6 & 98.1 & 90.1 & 08.0 \\
Metal Nut & 39.4 & 15.4 & 24.0 & \underline{92.9} & \textbf{85.6} & 07.3 & 92.6 & \underline{80.3} & 12.3 & \textbf{93.5} & 79.0 & 14.5 & 67.1 & 51.5 & 15.6 & 61.6 & 43.6 & 18.0 & 80.6 & 74.2 & 06.4 & 92.8 & 72.9 & 19.9 \\
Pill & 67.0 & 14.2 & 52.8 & 95.2 & \textbf{83.1} & 12.1 & \underline{96.4} & 79.4 & 17.0 & \textbf{96.5} & 70.0 & 26.5 & 53.1 & 51.2 & 01.9 & 81.7 & 57.5 & 24.2 & 89.1 & \underline{81.4} & 07.7 & 95.5 & 64.0 & 31.5 \\
Screw & 28.0 & 18.3 & 09.7 & \textbf{97.4} & 80.5 & 16.9 & \underline{97.2} & \textbf{85.1} & 12.1 & 95.8 & 73.6 & 22.2 & 16.6 & 33.5 & -16.9 & 77.2 & 56.1 & 21.1 & 90.7 & \underline{82.2} & 08.5 & 93.9 & 60.9 & 33.0 \\
Tile & 44.3 & 19.6 & 24.7 & 79.8 & 75.4 & 04.4 & 86.6 & 74.8 & 11.8 & \underline{89.1} & \textbf{78.2} & 10.9 & \textbf{95.4} & 74.4 & 21.0 & 66.8 & 46.1 & 20.7 & 77.3 & 74.4 & 02.9 & 87.9 & \underline{77.1} & 10.8 \\
Toothbrush & 50.5 & 13.8 & 36.7 & \underline{92.5} & \underline{83.4} & 09.1 & \textbf{92.6} & \textbf{85.0} & 07.6 & 91.8 & 78.3 & 13.5 & 38.7 & 41.6 & -02.9 & 81.6 & 63.1 & 18.5 & 85.9 & 79.0 & 06.9 & 91.1 & 73.6 & 17.5 \\
Transistor & 27.8 & 20.0 & 07.8 & \underline{91.7} & \underline{83.6} & 08.1 & 74.8 & 65.1 & 09.7 & 78.6 & 66.8 & 11.8 & 42.0 & 39.7 & 02.3 & 51.4 & 38.9 & 12.5 & \textbf{92.1} & \textbf{88.4} & 03.7 & 76.6 & 58.5 & 18.1 \\
Wood & 60.7 & 14.9 & 45.8 & \textbf{92.3} & \textbf{89.7} & 02.6 & \underline{92.0} & 83.5 & 08.5 & 90.5 & 77.1 & 13.4 & 67.6 & 58.2 & 09.4 & 78.6 & 63.9 & 14.7 & 89.5 & \underline{87.3} & 02.2 & 89.3 & 73.9 & 15.4 \\
Zipper & 55.6 & 17.2 & 38.4 & 94.3 & \textbf{74.5} & 19.8 & \textbf{95.7} & 73.4 & 22.3 & \underline{94.7} & 60.9 & 33.8 & 45.7 & 35.1 & 10.6 & 45.5 & 32.0 & 13.5 & 88.7 & \underline{73.7} & 15.0 & 89.5 & 55.5 & 34.0 \\
\bottomrule
\end{tabular}%
}
\vspace{0.5mm}

\end{table*}

\section{Experimental Results}
\label{sec:results}

\vspace{-1mm}\noindent\textbf{Overall Model Comparison}.
Table~\ref{tab:overall_model_comparison} compares eight representative methods under clean and shifted domains. It shows that strong clean performance does not necessarily imply robustness: the ordering of methods changes substantially between the clean and shifted columns, and the strongest methods are the ones that swap places. Overall, \textbf{UniAD}~\cite{Unified2024} and \textbf{MambaAD}~\cite{mambaad} are the most robust. UniAD is the clearest instance of the disconnect: it never ranks better than fourth on clean data, yet it ranks second under shift on every metric. MambaAD alone is both strong on clean data and stable under shift, ranking first under shift on every metric. \textbf{ViTAD}~\cite{vitad} is the reverse: it holds or ties the best clean value on eight of the nine metrics, yet never finishes better than fourth under shift.

The remaining methods change position far less. \textbf{RD}~\cite{deng2022anomalyRD} ranks third or fourth on clean data and third under shift on every metric, while \textbf{RD++}~\cite{tien2023revisitingRDPP} falls behind it despite comparable clean-domain accuracy, degrading more in localization. \textbf{SimpleNet}~\cite{liu2023simplenet}, \textbf{RealNet}~\cite{zhang2024realnet} and \textbf{PyramidalFlow}~\cite{lei2023pyramidflow} occupy the last three positions in both the clean and shifted columns under every metric. RealNet and SimpleNet begin from substantially lower clean accuracy, and their intermediate drops should therefore be read against that reduced range; PyramidalFlow ranks last under shift on every metric.

\vspace{1mm}\noindent\textbf{Shift-wise Results}.
Table~\ref{tab:shiftwise_detection_localization} shows that different shifts expose different failure modes. The hardest shifts by localization are packaging print (45.9 mAU-PRO averaged over methods), additive noise (52.1) and vignetting (56.5), while the mildest include specular intensity (70.3), gamma correction (70.1) and varnish appearance (69.7). This ordering does not follow the intuition that stronger pixel-level change is more damaging: the five shifts that alter tone or color globally, namely brightness, contrast, gamma correction, tint cast and color temperature, produce a larger mean pixel change than the other eleven (21.2 against 15.6 on a 0 to 255 scale), yet none is among the seven most damaging, every one of which varies spatially. \textbf{MambaAD}~\cite{mambaad} is the strongest method on 14 of 16 shifts for detection and 11 of 16 for localization, and \textbf{PyramidalFlow}~\cite{lei2023pyramidflow} is the weakest on all 16 shifts under both metrics.

Beyond the ordering, robustness is shift-specific: methods are not uniformly stable but stable against particular kinds of change. Measured relative to each method's own average, the methods that model global structure gain most under photometric shifts and lose most under scene-level shifts such as background swap, packaging print and directional lighting. \textbf{ViTAD}~\cite{vitad} is 11.6 points above its own mean on the photometric shifts and 14.6 points below it on the scene-level shifts, with MambaAD, \textbf{RD++}~\cite{tien2023revisitingRDPP} and \textbf{UniAD}~\cite{Unified2024} showing the same pattern more mildly. This is consistent with global object structure surviving changes in illumination and color while being destroyed when the background, printed markings, or lighting direction are altered. Notably, no design in our evaluation resists scene-level change: the four strongest methods overall are also the four most penalized by it.

The two sensor-pipeline shifts, additive noise and image compression, separate methods most sharply. Among the top performers, UniAD is the only one that shows no penalty on them relative to its own average, and they are the only shifts on which it widely outperforms MambaAD (81.8 against 74.8 mAU-PRO); under additive noise it reaches 79.9, nearly nine points above the next method. This is the behavior its feature jittering predicts, since training under feature-space noise is the closest available proxy to sensor noise at test time. The opposite case is RD++, which trails \textbf{RD}~\cite{deng2022anomalyRD} by only 2 to 4 points on the photometric, optical and surface shifts but by 16.5 points on the two sensor shifts, and by 29.5 points under additive noise alone (41.6 against 71.1). RD++ strengthens RD with compact projection and self-supervised optimal transport objectives that tighten the normal feature manifold; a tighter manifold improves clean separation but leaves less tolerance when the shift is itself a perturbation of features.

\vspace{1mm}\noindent\textbf{Category-wise Results}.
Tables~\ref{tab:categorywise_detection} and~\ref{tab:categorywise_segmentation} show that robustness is also strongly category-dependent. Averaged over the eight methods, zipper, capsule and pill lose the most localization accuracy under shift (23.4, 22.1 and 21.7 points of mAU-PRO), while transistor, cable and carpet lose the least (9.3, 10.8 and 12.2). Homogeneous textures that fill the frame entirely, such as carpet, degrade less than objects in six of the eight methods, the exceptions being the two weakest methods overall. A texture has no separate background to be elevated against the defect, so a shift moves the defect and its surroundings together, whereas an object sits in a near-constant field, 53.6\% of the frame for capsule and 77.4\% for screw, a region that varies little during training, so there is correspondingly little variation there for a model to have learned as normal.

\begin{figure*}[t]
 \centering
 \raisebox{0.689pt}{\includegraphics[width=0.21642\textwidth]{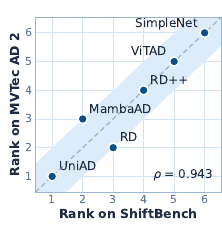}}\hfill
 \kern6pt\raisebox{-0.311pt}{\rule{0.4pt}{111.18pt}}\hfill
 \includegraphics[width=0.72556\textwidth]{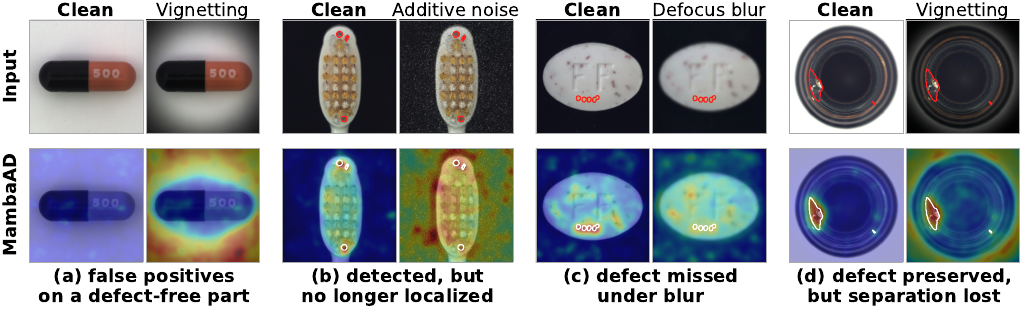}
 \vspace{-1mm}
 \caption{
 \textbf{Left:} Each method is placed at its rank by $\operatorname{mAU\text{-}PRO}$ loss on the \textit{ShiftBench} photometric shifts against its rank under MVTec AD~2, where both losses are averaged over three training runs. The diagonal marks exact agreement and the band agreement to within one rank.
 \textbf{Right:} failure modes, with MambaAD. Top row: inputs with
 the ground-truth defect outlined; bottom: anomaly maps. Each operating
 point is the largest anomaly value any clean defect-free image of that category produces.
 (a)~A defect-free capsule scores 0.029 when clean and 0.104
 under vignetting, against an operating point of 0.062; 53\% of its pixels are flagged.
 (b)~On a toothbrush the map spreads off the defect under additive noise: IoU (intersection over union) falls from 0.38
 to 0.00 while the image-level score is almost unchanged (0.100 to 0.104). (c)~A pill
 discoloration scoring 0.112 on clean data falls to 0.081 under defocus blur, below the 0.096
 operating point. (d)~On a bottle the defect holds its mean response (0.112 to 0.112) while the
 field around it rises from 0.014 to 0.053, taking the flagged fraction from 3.1\% to 28.0\%.
 }
 \label{fig:failure_cases}\vspace{-1mm}
\end{figure*}

Category difficulty appears to be largely a property of the data rather than of the architecture. The four strongest methods rank the fifteen categories similarly by their drop, agreeing at a mean pairwise Spearman rank correlation~\cite{spearman1904proof} of $0.79$. Clean accuracy, however, does not predict the difficult categories: clean performance and the subsequent drop correlate at only a Pearson $r$~\cite{pearson1895notes} of $0.26$.

How far the categories spread apart under shift varies with the architecture. Every method that retains its localization ability spreads further apart across categories under shift than on clean data: the per-category standard deviation of mAU-PRO grows from 4.5 to 7.8 points for \textbf{MambaAD}~\cite{mambaad}, from 6.7 to 8.2 for \textbf{RD}~\cite{deng2022anomalyRD} and from 4.9 to 10.3 for \textbf{ViTAD}~\cite{vitad}. The two weakest methods move the other way, and one of them does so completely. \textbf{PyramidalFlow}~\cite{lei2023pyramidflow} contracts from 15.9 points to 2.6, and its shifted scores leave it at chance on every one of the fifteen categories, so its per-category drop is a near-perfect mirror of its clean score ($r = 0.99$, against $0.07$ for MambaAD and $-0.21$ for \textbf{UniAD}~\cite{Unified2024}). This is the category-level signature of likelihood-based normality: the anomaly score is driven mainly by generic local structure rather than by structure specific to the target data~\cite{kirichenko2020why}, so little category-specific information is left to survive a change in acquisition, and what appears as category-dependent robustness is decided largely by where the method began.

\vspace{1mm}\noindent\textbf{Image-level Detection versus Pixel-level Localization}.
Tables~\ref{tab:overall_model_comparison} and~\ref{tab:shiftwise_detection_localization} show localization degrading more than detection for seven of the eight methods, and pixel-level mAP falling further than pixel-level AU-ROC for most, mAP being the more sensitive of the two to false positives, indicating that the loss comes from normal regions gaining anomaly score rather than from defects losing it. The $\operatorname{mF}_{1}\text{-max}$ (clean $\tau$) column of Table~\ref{tab:overall_model_comparison}, which holds the threshold fixed at its clean value, makes this direct: most methods degrade more at that fixed point than when the threshold is re-optimized on each domain, and the counts behind it show recall rising under shift for every method while the pixel false-positive rate rises two- to fourteen-fold (Table~S2, \textbf{supplementary material}). Shift therefore does not stop these detectors from finding defects; it invalidates the threshold they were calibrated with. \textbf{RealNet}~\cite{zhang2024realnet} uniquely shows a larger drop in image mAUROC (16.8 points) than mAU-PRO (9.4 points). Its residual selection retains only the largest responses, making image scores based on the maximum anomaly value particularly sensitive to shifts that elevate responses across the image.
\vspace{-1mm}
\section{Analysis and Discussion}
\label{sec:analysis}
\vspace{-1mm}
\noindent\textbf{External Validation with Physically Captured Shifts.}
Table~\ref{tab:overall_model_comparison} orders the eight methods by shift-induced loss. To test whether this ordering persists under physical shifts, we compare it with MVTec AD~2~\cite{heckler2025mvtecad2}, which recaptures each scene under five lighting conditions, two exposure changes and three added spotlights, with fixed object position and camera parameters. We trained all eight methods on MVTec AD~2 under the same protocol and evaluated clean and shifted domains. \textbf{RealNet}~\cite{zhang2024realnet} and \textbf{PyramidalFlow}~\cite{lei2023pyramidflow} reach 20.8 and 19.7 clean $\operatorname{mAU\text{-}PRO}$, versus 44.9 to 57.5 for the other six; both are near chance on clean localization, so we restrict the comparison to the remaining six. We train each remaining method with three seeds for both benchmarks and average its clean-to-shift $\operatorname{mAU\text{-}PRO}$ drop.

Since MVTec AD~2 varies lighting alone, we first compare it with our photometric family, namely brightness, contrast, gamma correction, tint cast and color temperature, aggregated over all five severity levels. The two rankings agree at a Spearman rank correlation of $0.943$ (Fig.~\ref{fig:failure_cases}, left). Both identify \textbf{SimpleNet}~\cite{liu2023simplenet}, \textbf{ViTAD}~\cite{vitad} and \textbf{RD++}~\cite{tien2023revisitingRDPP} as the three most fragile methods and \textbf{UniAD}~\cite{Unified2024} as the most robust; the only disagreement is the order of \textbf{MambaAD}~\cite{mambaad} and \textbf{RD}~\cite{deng2022anomalyRD}, whose mean MVTec AD~2 drops differ by only 0.4 points.

MVTec AD~2 covers only lighting, while several damaging \textit{ShiftBench} shifts alter scene context or spatial illumination. We therefore also train the same six methods on RobustAD~\cite{pemula2025robust}, which physically recaptures industrial parts under controlled acquisition changes, and compare the two target conditions with direct \textit{ShiftBench} counterparts, averaging drops over three runs. RobustAD background changes on MetalParts correlate at $0.829$ with \textit{ShiftBench} background swap; both rank \textbf{MambaAD} most robust and \textbf{SimpleNet} and \textbf{ViTAD} least robust. The RobustAD shadow condition on PCB similarly correlates with \textit{ShiftBench} directional lighting at $0.771$, with \textbf{RD} most robust and ViTAD and SimpleNet least. Several robustness orderings persist under real illumination, background and shadow changes. This does not establish physical equivalence for every shift, but extends validation beyond illumination.

\vspace{1mm}\noindent\textbf{Qualitative Failure Cases.} Tables~\ref{tab:categorywise_detection}
and~\ref{tab:categorywise_segmentation} reveal four failure modes in two groups: normal regions gaining anomaly score, and defects losing it. The most prevalent is false-positive proliferation on shifted normal regions~(Fig.~\ref{fig:failure_cases}a): shifts that modify surface texture or illumination cause otherwise-normal regions to receive elevated scores, inflating pixel-level false-positive rates and degrading mAU-PRO. The elevation is a property of the surface rather than of the perturbation: under tint cast, carpet receives a larger mean absolute pixel change than capsule (19.7 against 17.3 on a 0 to 255 scale), yet \textbf{MambaAD}~\cite{mambaad}'s mean response outside the defect rises by 1.2\% on carpet against 47.8\% on capsule, an ordering each of the five strongest methods reproduces. The failure is worst for categories whose surroundings vary little, where MambaAD's mAU-PRO falls from 92.9 to 68.0 on capsule. A second mode is boundary drift~(Fig.~\ref{fig:failure_cases}b): when a shift raises the response across the whole part, the map spreads off the defect while the image score is unchanged. On toothbrush under additive noise MambaAD loses 18.5 points of mAU-PRO against 0.8 of image mAU-ROC, and defect overlap falls to zero.
\vspace{-1mm}

The remaining two reverse the direction, and the defect itself is what loses. Blur smooths the surface detail a detector relies on, so thin or low-contrast flaws fall below an operating point calibrated on clean data~(Fig.~\ref{fig:failure_cases}c). This is not a benchmark-wide trend, since at a frozen threshold recall rises under both blurs for every method but \textbf{RealNet}~\cite{zhang2024realnet}, but it is common per instance: 64 defects clear MambaAD's clean operating point and then fail to under blur, 25 on pill alone. The fourth is confined to one shift. Vignetting is the only one of the sixteen for which pixel recall at a frozen threshold does not rise, falling for four of the six functioning methods while the false-positive rate still multiplies by 5.5. The corner attenuation lifts the surrounding field without carrying the defect with it~(Fig.~\ref{fig:failure_cases}d), so the defect stops standing out against its own background, reaching the third mode's outcome by the opposite route. These confirm that robustness analysis requires both detection and localization metrics, as each exposes vulnerabilities the other misses.

\section{Conclusion}

We introduced \textit{ShiftBench}, a benchmark for evaluating industrial visual anomaly detection under deployment-relevant distribution shifts. Through controlled shift generation, human quality assurance, and complementary shift-wise and category-wise protocols, \textit{ShiftBench} enables assessment of detection, localization, and threshold reliability. Our evaluation shows that strong clean-domain performance does not consistently translate to robustness under acquisition variability. Pixel-level localization and fixed-threshold operation are particularly vulnerable, with degradation varying across shift types and industrial categories. The robustness ordering of the methods on \textit{ShiftBench} also agrees with their ordering under physically captured illumination, background and shadow changes. \textit{ShiftBench} provides a foundation for developing anomaly detectors that remain reliable beyond controlled laboratory conditions.

{
 \small
 \bibliographystyle{ieeenat_fullname}
 \bibliography{main}
}

\clearpage
\appendix
\twocolumn[{\centering\Large\bfseries Supplementary Material\par\vspace{1.2em}}]
\setcounter{section}{0}\setcounter{figure}{0}\setcounter{table}{0}\setcounter{footnote}{0}
\renewcommand{\thesection}{\Alph{section}}
\renewcommand{\thetable}{S\arabic{table}}
\renewcommand{\thefigure}{S\arabic{figure}}
\captionsetup{font=small,labelfont=bf}
\makeatletter
\long\def\@makefntext#1{\parindent 1em\noindent\hb@xt@1.8em{\hss\@makefnmark}%
  \rightskip=0pt plus 2em\relax #1}
\makeatother

\noindent\rule{\columnwidth}{0.4pt}
\vspace{0.4em}

\noindent\textbf{Scope.} This supplementary provides the implementation and construction details
for \shiftbench{} that could not be accommodated within the main paper, organized into four parts:

\begin{enumerate}\itemsep0.2em
\item[(1)] \textbf{How the benchmark was built.} A qualitative account of the generation pipeline:
      how the severity-conditioned prompts were written, how Nano-Banana and Nano-Banana~Pro were
      each used and why the work was split between them, and how the generated images were
      reviewed and regenerated, with the pipeline's limitations stated throughout.
      (Section~\ref{sec:construction}.)
\item[(2)] \textbf{Whether the masks still fit.} A quantitative check of every generated anomalous image
      against its source: how well the inherited masks remain aligned and how closely the
      generated defects match the originals, for every shift.
      (Section~\ref{sec:supp_fidelity}.)
\item[(3)] \textbf{What a frozen threshold costs.} The pixel recall and false-positive rates
      behind the $\operatorname{mF}_{1}\text{-max}$ (clean $\tau$) column of the main paper,
      for every method on the clean and shifted domains.
      (Section~\ref{sec:supp_frozen}.)
\item[(4)] \textbf{More of the dataset.} A qualitative plate for every
      shift type, so the reader can see what the benchmark actually contains.
      (Section~\ref{sec:dataset}.)
\end{enumerate}

\vspace{0.4em}
\noindent\rule{\columnwidth}{0.4pt}

\section{Benchmark Construction}
\label{sec:construction}

\begin{figure}[t]
\centering
\includegraphics[width=\columnwidth]{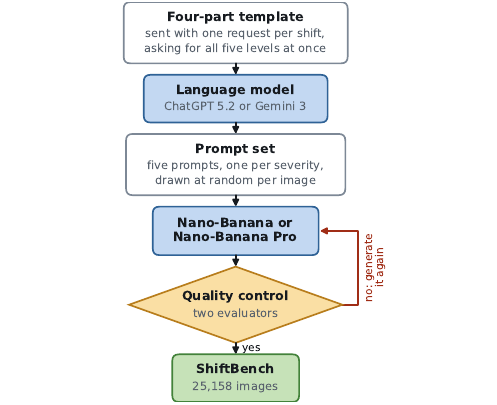}
\caption{A high-level view of how \shiftbench{} is built. The four-part template is sent to a
language model together with a request naming one shift, and the prompt set it returns drives the
image generation models. Quality control applies the five criteria of Section~\ref{sec:qc}; a
rejected image is generated again.}
\label{fig:overview}
\end{figure}

\shiftbench{} is constructed by a three-stage generation-and-verification pipeline applied
to the MVTec AD test set~\cite{bergmann2019mvtec}: (i)~prompt generation and design, (ii)~large-scale generative
synthesis, and (iii)~quality control and regeneration, summarized in
Figure~\ref{fig:overview}. Each stage is described in turn below.
Prompt sets were judged by both evaluators. Generated images were screened in full by the first
evaluator, and a random sample of the accepted images was re-checked independently by the second.
Either could reject a sample alone, so a prompt set or an image survives only if neither objected.

\subsection{Stage 1: Prompt Generation and Design}
\label{sec:pipeline}\label{sec:prompts}
\paragraph{Fixing the shape by trial and error.}
The prompts that drive image synthesis were not written by hand, and the form of the request that
produces them was not fixed in advance either. Our first prompts were written per MVTec~AD category
as well as per shift, and each one described the object to the generator in detail: that the capsule
carries a printed label, that the pill has the letters FF embossed on its face, that the cable
shows three color-coded wires in cross-section, and so on.
The intention was to tell the model what the object normally looks like, so that it would
leave those features intact while applying the shift. The
effect was the opposite. Prompts written this way are long, and they interacted badly with the
smaller synthesis engine: Nano-Banana would lose the thread of a long instruction and produce
degenerate output. Three failure modes were characteristic. First, numerals present in the prompt were
sometimes rendered into the image as visible digits, which we observed on bottle. Second, printed
text on the object was replaced with different text, most often the label on capsule. Third,
described colors were altered rather than left alone: on cable the wires were recolored, sometimes
leaving two of them the same color and destroying the coding that separates them. In each case the
model was acting on what we had described to it instead of leaving it alone.

We therefore stopped describing the object. Later prompts name only the shift, run to roughly one
hundred words, and are written once per shift type rather than once per shift and category. The
failure modes disappeared. Nano-Banana~Pro did not exhibit this sensitivity and would have
tolerated longer instructions, but we kept the prompts uniform so that the two engines could be
driven from the same text. Every round of this was judged the same way: the two evaluators
inspected the resulting images and iterated on the wording until both agreed.

\paragraph{The prompt template.}
What survived those first attempts was distilled into a fixed four-part template. The template is a
shape rather than a text: it fixes what a prompt must contain, and the language model supplies the
words. Every concrete quantity quoted below, every color temperature, every exposure value, every
causal explanation, was chosen by that model, not by us.

First, each prompt opens and closes with an \emph{invariance clause}, requiring
that the output ``maintains the identical resolution, size, subject, and composition of the
original input'' and ends by ``strictly adhering to the input image's original specifications.''
Second, it supplies \emph{physical grounding}, naming the perturbation together with a plausible
sensor-level or optical cause: impulse noise, for example, is attributed to ``a significantly
corrupted data transmission or severe sensor hot/dead pixel issues'' rather than described merely
as speckle, and vignetting is specified as a radial luminance falloff with a stated roll-off
profile. Third, it \emph{calibrates the severity word}: where a physical unit exists the prompt
states an explicit range, so that white-balance shifts name target correlated color temperatures of
approximately 2400--2800\,kelvin (K) for extreme warm and 9500--12000\,K for extreme cool, and
vignetting names a corner attenuation of $-3.5$ to $-4.5$ exposure values (EV) at the extreme
level; where no such unit exists, severity is expressed as detectability, the extreme level being
``visually overwhelming'' and the subtle level ``virtually invisible'' outside direct comparison
with the original. Fourth and last, it lists \emph{negative constraints}, the things that must not
change: no halos, banding, gamut clipping, exposure or contrast alteration, local edits, or
sharpening. Some of these constraints were written by the language model itself; the rest were
added in response to an observed failure. The background swap set, for instance, had to state that the
effect be achieved ``without any change to the scene's lighting'' because early generations
produced the neutral background by dimming the whole scene. In short, we fixed the shape of the
prompt and the language model filled it in.

\paragraph{Obtaining a prompt set.}
For each shift type we then asked a language model for all five severity levels in a single
request, supplying the template alongside it, and we refer to the five prompts it returns as the
\emph{prompt set} for that shift. For additive noise, for example, the request read
\emph{``Generate prompts for a noise-addition shift for subtle, mild, moderate, intense, and
extreme shift severity levels, considering the prompt template.''} Asking for all five together,
rather than issuing five independent requests, means they are authored relative to one another,
which is what makes the resulting severity scale internally monotonic. We used ChatGPT~5.2 and
Gemini~3 interchangeably for this step; some shift types were written with one and some with the
other, and we did not compare them.

\paragraph{Validating a prompt set.}
A set was not used as it stood. Each one was run on a small sample of images to check two things:
that it produced the shift that had been asked for and not some other change, and that severity
rose across the five levels rather than saturating early. A set that failed outright was
regenerated in full. A set that failed only on particular categories, where neither engine could
act on that wording for those objects, was rewritten for them, which is where the class-specific
prompts described next come from. A set was adopted only once both evaluators agreed, and the
prompts as returned, unedited, are what the image engines were then driven with.

\paragraph{Shared and class-specific prompts.}
A prompt set is written per shift type. A small number of categories needed their own wording, and in every case the reason
was that the engine could not identify the region the shift was supposed to act on. The clearest
example is background swap on cable, where the background had to be named explicitly by
color before the model would change the surround rather than the object; a comparable adjustment
was needed for transistor, and packaging print required its own wording for zipper.
These class-specific variants are the exception: most shift types use a single prompt set
throughout.

\paragraph{Severity scale.}
Each source image is assigned \textbf{one} severity level, drawn uniformly at random from the five
by a pseudo-random generator. Each source image yields exactly one shifted image, which makes the clean-versus-shifted comparison a matched comparison at the
category level.

\subsection{Stage 2: Generative Synthesis}
\label{sec:infra}

\paragraph{Two-tier generative engine.}
Synthesis uses two generative engines. Nano-Banana (model identifier
\textit{gemini-2.5-flash-image}\footnote{\url{https://ai.google.dev/gemini-api/docs/models/gemini-2.5-flash-image}}) is driven programmatically through the Google \textit{genai}
Python SDK using an API key supplied through the environment; Nano-Banana~Pro (model identifier
\textit{gemini-3-pro-image}\footnote{\url{https://ai.google.dev/gemini-api/docs/models/gemini-3-pro-image}}) is the stronger model and was used wherever the smaller one could not
produce acceptable output. Across the 25,158 generated images, Nano-Banana produced 71.6\% and
Nano-Banana~Pro the remaining 28.4\%.

The split was decided empirically rather than in advance. Nano-Banana handles photometric and sensor shifts
well: additive noise, brightness, chromatic change, contrast, color temperature, gamma, and tint
cast were all produced with it (bottle, and part of zipper, excepted).
It struggled in three regimes. Optical shifts were the hardest, with motion blur the most troublesome and
defocus blur close behind. Shifts requiring the model to reason about scene structure rather than
appearance, principally background swap, were unreliable. And bottle was problematic
across shift types, apparently because the engine did not reliably recognize the object.

Nano-Banana~Pro was therefore used for the shifts the smaller engine could not deliver at all,
namely specular intensity, image compression, and packaging print; for most of directional
lighting; and for the portions of
other shifts where Nano-Banana failed: most of bottle, part of zipper, and the bottle, cable,
metal nut, screw, transistor and zipper portions of background swap. Where Nano-Banana required many regeneration
attempts to yield a single usable image, we treated that as a signal to move the shift to Pro for
that category. Pro was markedly more faithful in preserving the intended shift.

Nano-Banana~Pro had one recurring difficulty of its own: for background swap it too could fail to identify the
background until the prompt named the background color explicitly, which is why that shift carries
class-specific prompt text for cable.

\subsection{Stage 3: Quality Control and Regeneration}
\label{sec:qc}

Every generated image was reviewed against the clean image it was derived
from, and accepted only if it satisfied all of the following. Each criterion is stated together
with the failure that violated it in practice; all of these were observed with Nano-Banana and were
largely absent with Nano-Banana~Pro.

\begin{enumerate}\itemsep0.25em
\item[(i)] \textbf{The shift is present, at the level the image was assigned.} Severity is drawn at
      random per image, so the criterion is agreement with the level that was drawn: an image
      assigned \emph{mild} must read as mild. When an image was regenerated, it was regenerated at
      the same level it had originally been assigned.

\item[(ii)] \textbf{The anomaly is untouched.} The shift applies to the image as a whole, and the
      defect is part of that image; what must survive unchanged is the defect itself, its location,
      its extent and its structure, so that the original ground-truth mask still describes it. This
      was the most common and most damaging failure: the anomaly removed outright, seen on metal nut
      and less often on pill, or exchanged for a different one, seen on toothbrush. Such an image is
      not merely low quality but incorrectly labeled.

\item[(iii)] \textbf{The scale and framing match.} The object must not be enlarged, shrunk,
      compressed or expanded relative to the clean image. Placing the two side by side, the
      correspondence has to be exact to the eye. Rescaling was most frequent on pill, zipper,
      capsule and toothbrush.

\item[(iv)] \textbf{The object is still the same object.} Not a re-drawn or substituted instance of
      the same category, and not missing any of its parts. On capsule and zipper the model sometimes
      replaced the object with a clean instance of its own category, which erases the defect along
      with it; on metal nut a structural part could simply go missing.

\item[(v)] \textbf{Only the requested shift is present.} No second shift may be superimposed on the
      intended one, which would make the image unusable whatever its quality, since each carries
      exactly one shift label. In practice the second shift was mostly photometric: an overall
      brightening or dimming of the scene, or a vignette introduced at the frame corners, riding
      along with the shift that had actually been requested.
\end{enumerate}

Rejected samples were regenerated until acceptable. Difficulty was markedly uneven across
categories: screw was the most reliable, while capsule, metal nut and bottle accounted for a
disproportionate share of the regeneration effort. Among shift types, tint cast, vignetting, additive noise and
color temperature needed the fewest second attempts.

\section{Mask and Defect Fidelity}
\label{sec:supp_fidelity}

Table~\ref{tab:supp_fidelity} compares every generated anomalous image with its source. For alignment, each generated image and its source are resized to the same size and smoothed with a Gaussian whose standard deviation is 0.4\% of the image dimension, and their displacement is estimated by phase correlation and expressed relative to the image dimension. Defect fidelity is the Pearson correlation of smoothed grayscale intensities between the generated and source images inside the inherited defect mask. The surrounding surface is a band that adjoins the mask on the outside, with a width of half the defect's equivalent radius (the radius of a circle of the same area), capped at 4 to 6\% of the image dimension for the largest 40\% of defects, so that the band stays close to the defect. The ratio is the median defect correlation divided by the median correlation in this band.

Three rows stand apart. Defocus and motion blur keep the inherited mask within 0.4\% of the image dimension for about 88\% of images, against 95.4 to 99.8\% for every other shift. This is consistent with blur suppressing the fine detail that phase correlation relies on: the share outside 0.4\% rises from 6 to 11\% at the subtle and mild levels to 13 to 30\% at the intense and extreme levels, while for brightness it remains at or below 3.3\% at every level. Within 0.8\%, both blur shifts exceed 93\%, and their defect-to-surrounding correlation ratios remain near one (0.99 and 0.98). Directional lighting has the lowest defect correlation, 0.77, although 97.9\% of its masks remain aligned. The correlation decreases with the strength of the lighting change, from 0.87 at the subtle level to 0.52 at the extreme level, while the surrounding surface decreases in parallel from 0.88 to 0.54. Consequently, the defect-to-surrounding ratio remains between 0.97 and 1.04 at every level while at least 95\% of the masks remain aligned; by comparison, the correlation under brightness remains above 0.97 throughout. The changed illumination therefore alters the brightness pattern of the defect and its surroundings together, rather than the defect's position or shape.

\begin{table}[t]
\centering
\footnotesize
\setlength{\tabcolsep}{3.3pt}
\caption{Mask alignment and defect fidelity per shift, over generated anomalous images.}
\label{tab:supp_fidelity}
\begin{tabular}{lcccc}
\toprule
& \multicolumn{2}{c}{Mask aligned (\%)} & \multicolumn{2}{c}{Defect} \\
\cmidrule(lr){2-3}\cmidrule(lr){4-5}
Shift & ${\le}0.4\%$ & ${\le}0.8\%$ & $r$ & ratio \\
\midrule
Additive Noise       & 97.9 & 98.6  & 0.960 & 1.00 \\
Background Swap      & 99.1 & 99.2  & 0.991 & 1.00 \\
Brightness           & 98.0 & 98.3  & 0.985 & 1.00 \\
Chromatic Aberration & 98.8 & 99.8  & 0.981 & 1.00 \\
Color Temperature    & 99.4 & 99.7  & 0.990 & 1.00 \\
Contrast             & 96.5 & 97.4  & 0.983 & 1.00 \\
Defocus Blur         & 87.4 & 95.0  & 0.960 & 0.99 \\
Directional Lighting & 97.9 & 98.9  & 0.773 & 1.01 \\
Gamma Correction     & 97.9 & 98.6  & 0.985 & 1.00 \\
Image Compression    & 99.7 & 99.9  & 0.992 & 1.00 \\
Motion Blur          & 88.2 & 93.6  & 0.947 & 0.98 \\
Packaging Print      & 99.5 & 99.8  & 0.994 & 1.00 \\
Specular Intensity   & 99.5 & 99.5  & 0.949 & 1.00 \\
Tint Cast            & 99.8 & 100.0 & 0.992 & 1.00 \\
Varnish Appearance   & 95.4 & 98.0  & 0.977 & 1.01 \\
Vignetting           & 97.3 & 98.1  & 0.968 & 1.03 \\
\midrule
All                  & 96.9 & 98.3  & 0.982 & 1.00 \\
\bottomrule
\end{tabular}
\end{table}

\section{Recall and False Positives at a Fixed Operating Point}
\label{sec:supp_frozen}

The $\operatorname{mF}_{1}\text{-max}$ (clean $\tau$) column of Table~2 in the main paper fixes,
for each category, the threshold that maximises pixel $\operatorname{F}_{1}$ on the clean data and
reuses it unchanged on every shifted domain. Table~\ref{tab:supp_frozen} reports the pixel-level
recall and false-positive rate underlying that column, averaged over the categories in which each
shift was generated and, for the shifted columns, over the sixteen shifts.

Recall increases under shift for all eight methods, by between 5.0 and 37.3 points, while the
false-positive rate multiplies by between 2.3 and 14.1 times. The detectors therefore continue to
respond to the defects; what changes is that normal regions begin to clear the same threshold. This
is why every metric that re-optimises its threshold per domain understates the degradation a
deployed detector would experience, and why the frozen-threshold drops in Table~2 exceed the
re-optimised ones for most methods.

\begin{table}[t]
\centering
\footnotesize
\setlength{\tabcolsep}{3.3pt}
\caption{Pixel-level recall and false-positive rate at the frozen threshold. \textit{C} is the
clean domain and \textit{S} the mean over the sixteen shifted domains.}
\label{tab:supp_frozen}
\begin{tabular}{lccccccc}
\toprule
& \multicolumn{3}{c}{Recall (\%)} & \multicolumn{3}{c}{False-positive rate (\%)} \\
\cmidrule(lr){2-4}\cmidrule(lr){5-7}
Method & C & S & $\Delta$ & C & S & factor \\
\midrule
MambaAD~\cite{mambaad}              & 67.4 & 73.6 & $+$6.2  & 2.05 & 8.37  & $\times$4.1 \\
RD~\cite{deng2022anomalyRD}         & 66.8 & 74.9 & $+$8.1  & 2.27 & 11.96 & $\times$5.3 \\
RD++~\cite{tien2023revisitingRDPP}  & 66.9 & 79.0 & $+$12.1 & 1.93 & 16.02 & $\times$8.3 \\
UniAD~\cite{Unified2024}            & 61.4 & 66.4 & $+$5.0  & 3.17 & 7.36  & $\times$2.3 \\
ViTAD~\cite{vitad}                  & 66.3 & 81.6 & $+$15.3 & 1.59 & 18.89 & $\times$11.8 \\
SimpleNet~\cite{liu2023simplenet}   & 48.0 & 59.3 & $+$11.3 & 6.29 & 19.45 & $\times$3.1 \\
RealNet~\cite{zhang2024realnet}     & 35.0 & 40.6 & $+$5.6  & 0.76 & 10.67 & $\times$14.1 \\
PyramidalFlow~\cite{lei2023pyramidflow} & 32.9 & 70.2 & $+$37.3 & 5.55 & 49.63 & $\times$8.9 \\
\bottomrule
\end{tabular}
\end{table}

\section{The Dataset}
\label{sec:dataset}

\label{sec:stats}
Each shift type is applied to the MVTec~AD test set, producing one shifted image for every source
image. Six shift types are defined
only over a subset of categories: background swap and packaging print omit the texture categories,
directional lighting omits those and zipper, varnish appearance omits carpet and grid, specular
intensity omits carpet, and vignetting is absent for hazelnut, metal nut, pill and toothbrush. In each case the
shift has no physical meaning for the categories it omits: there is no background to replace and no
packaging to print on in the flat texture categories carpet, grid, leather, tile and wood, no coherent
surface for a directional light to fall across and too little relief on a zipper for one to model,
and no visible corner falloff to apply where the
object already sits centered against a black field.

\subsection{Qualitative Examples of Distribution Shifts}
\label{sec:qualitative}

\begin{figure*}[t]
\centering
\includegraphics[width=\textwidth]{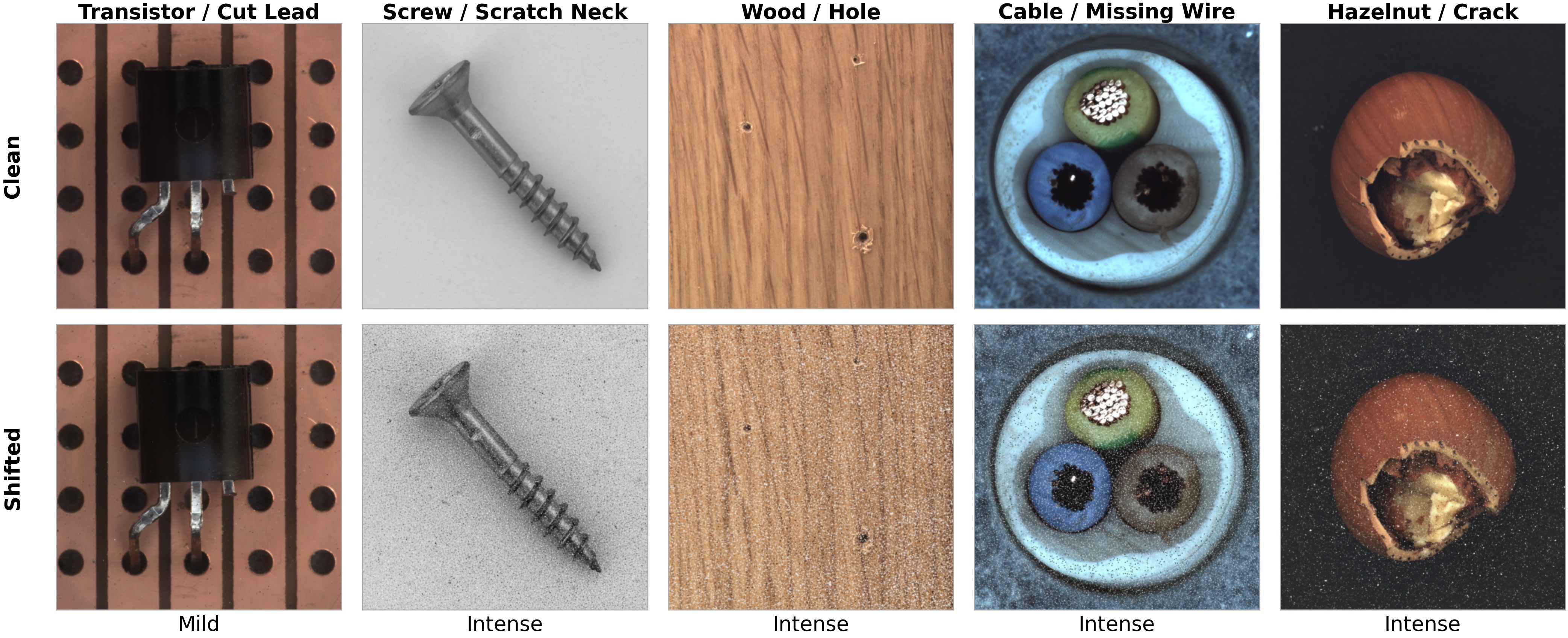}
\caption{\textbf{Additive Noise.} Five examples spanning different MVTec~AD categories and defect types, ordered by increasing severity. Top row: the clean image. Bottom row: the corresponding \shiftbench{} image; the severity level realized for each example is printed beneath its column. Examples shown: transistor (mild), screw (intense), wood (intense), cable (intense), hazelnut (intense).}
\label{fig:plate_additive_noise}
\end{figure*}

\begin{figure*}[t]
\centering
\includegraphics[width=\textwidth]{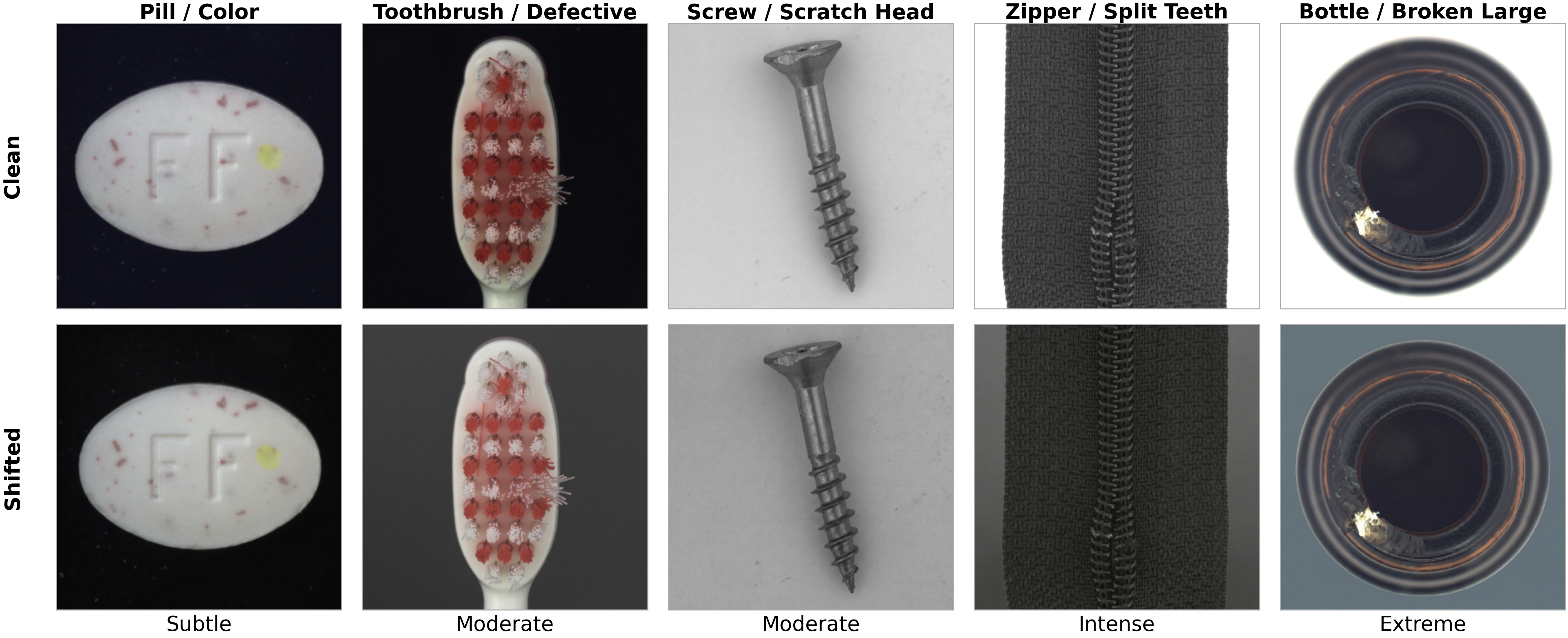}
\caption{\textbf{Background Swap.} Five examples spanning different MVTec~AD categories and defect types, ordered by increasing severity. Top row: the clean image. Bottom row: the corresponding \shiftbench{} image; the severity level realized for each example is printed beneath its column. Examples shown: pill (subtle), toothbrush (moderate), screw (moderate), zipper (intense), bottle (extreme).}
\label{fig:plate_background_swap}
\end{figure*}

\begin{figure*}[t]
\centering
\includegraphics[width=\textwidth]{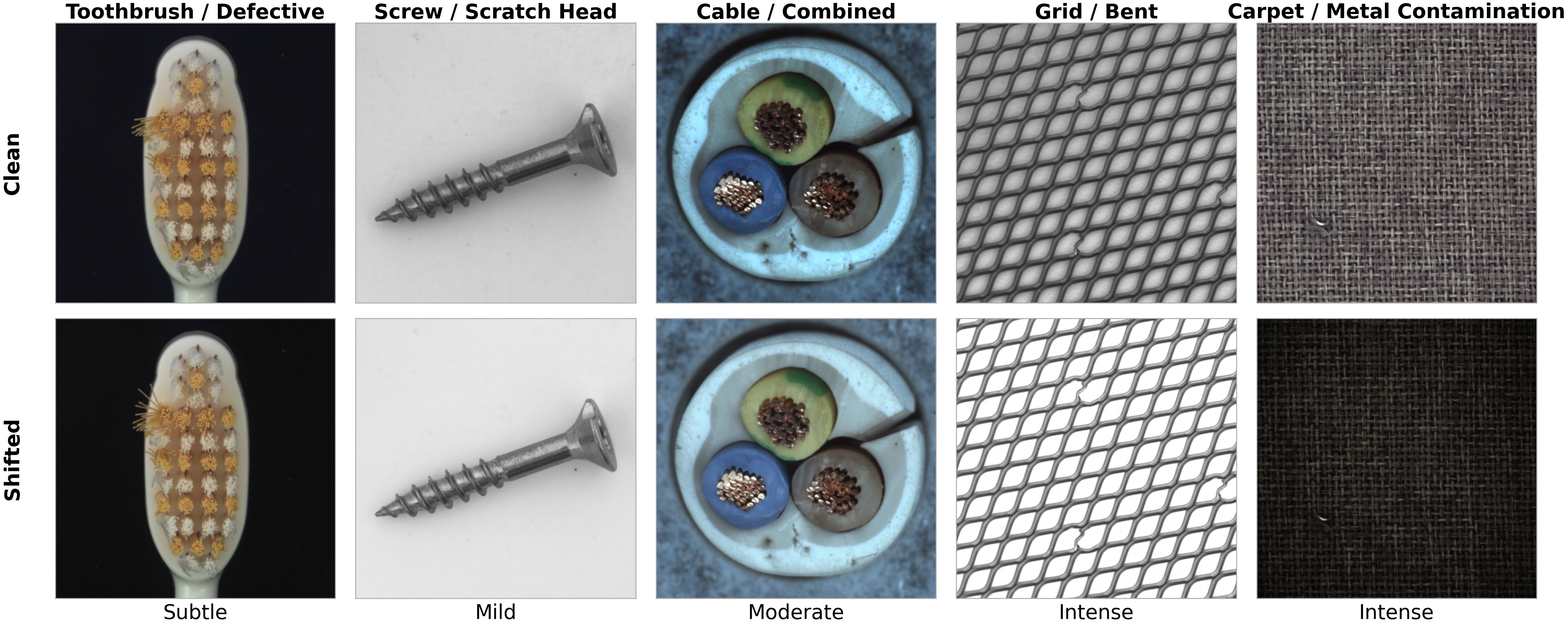}
\caption{\textbf{Brightness.} Five examples spanning different MVTec~AD categories and defect types, ordered by increasing severity. Top row: the clean image. Bottom row: the corresponding \shiftbench{} image; the severity level realized for each example is printed beneath its column. Examples shown: toothbrush (subtle), screw (mild), cable (moderate), grid (intense), carpet (intense).}
\label{fig:plate_brightness}
\end{figure*}

\begin{figure*}[t]
\centering
\includegraphics[width=\textwidth]{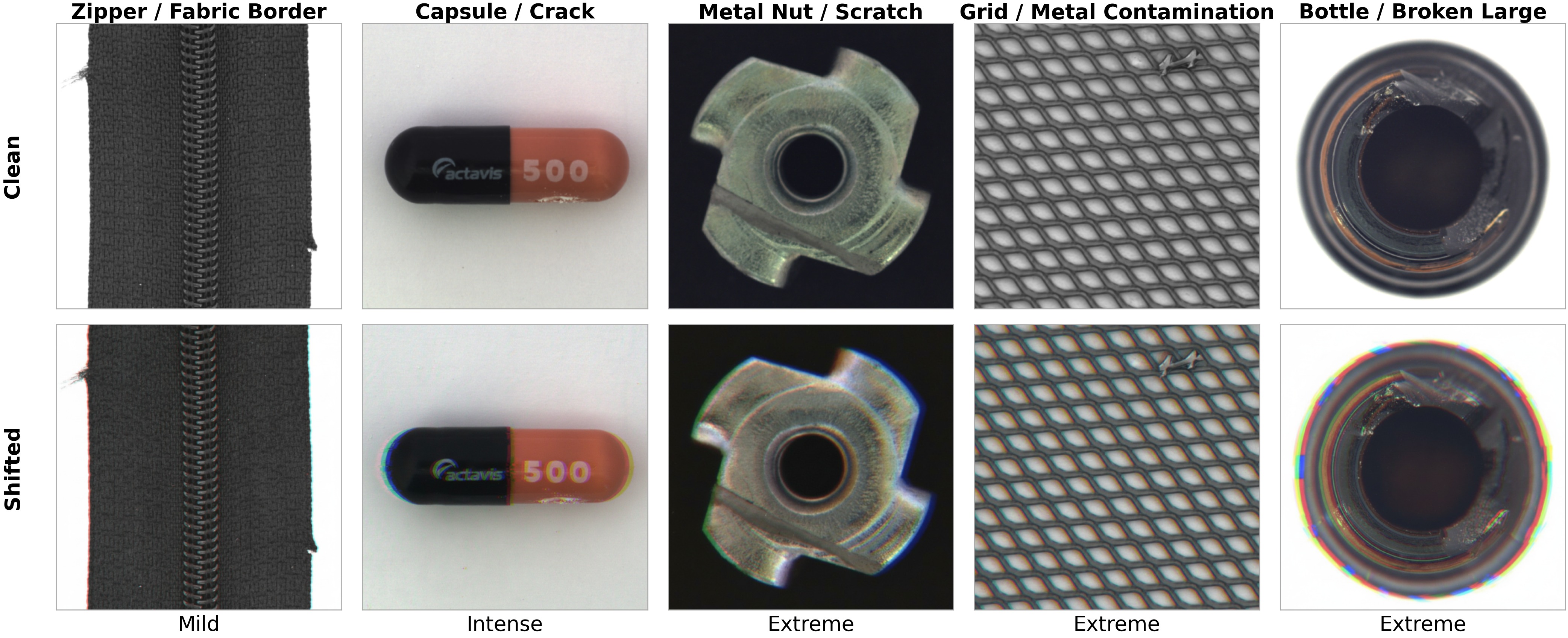}
\caption{\textbf{Chromatic Aberration.} Five examples spanning different MVTec~AD categories and defect types, ordered by increasing severity. Top row: the clean image. Bottom row: the corresponding \shiftbench{} image; the severity level realized for each example is printed beneath its column. Examples shown: zipper (mild), capsule (intense), metal nut (extreme), grid (extreme), bottle (extreme).}
\label{fig:plate_chromatic}
\end{figure*}

\begin{figure*}[t]
\centering
\includegraphics[width=\textwidth]{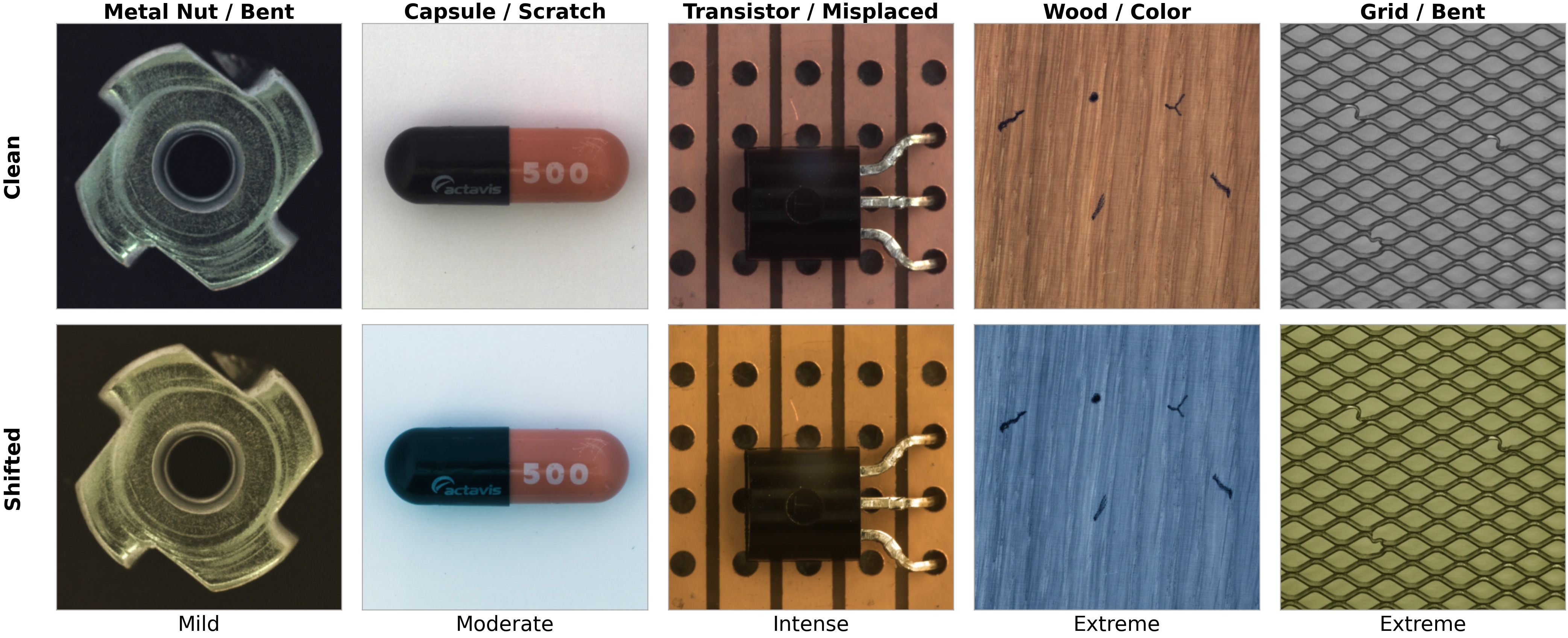}
\caption{\textbf{Color Temperature.} Five examples spanning different MVTec~AD categories and defect types, ordered by increasing severity. Top row: the clean image. Bottom row: the corresponding \shiftbench{} image; the severity level realized for each example is printed beneath its column. Examples shown: metal nut (mild), capsule (moderate), transistor (intense), wood (extreme), grid (extreme).}
\label{fig:plate_color_temperature}
\end{figure*}

\begin{figure*}[t]
\centering
\includegraphics[width=\textwidth]{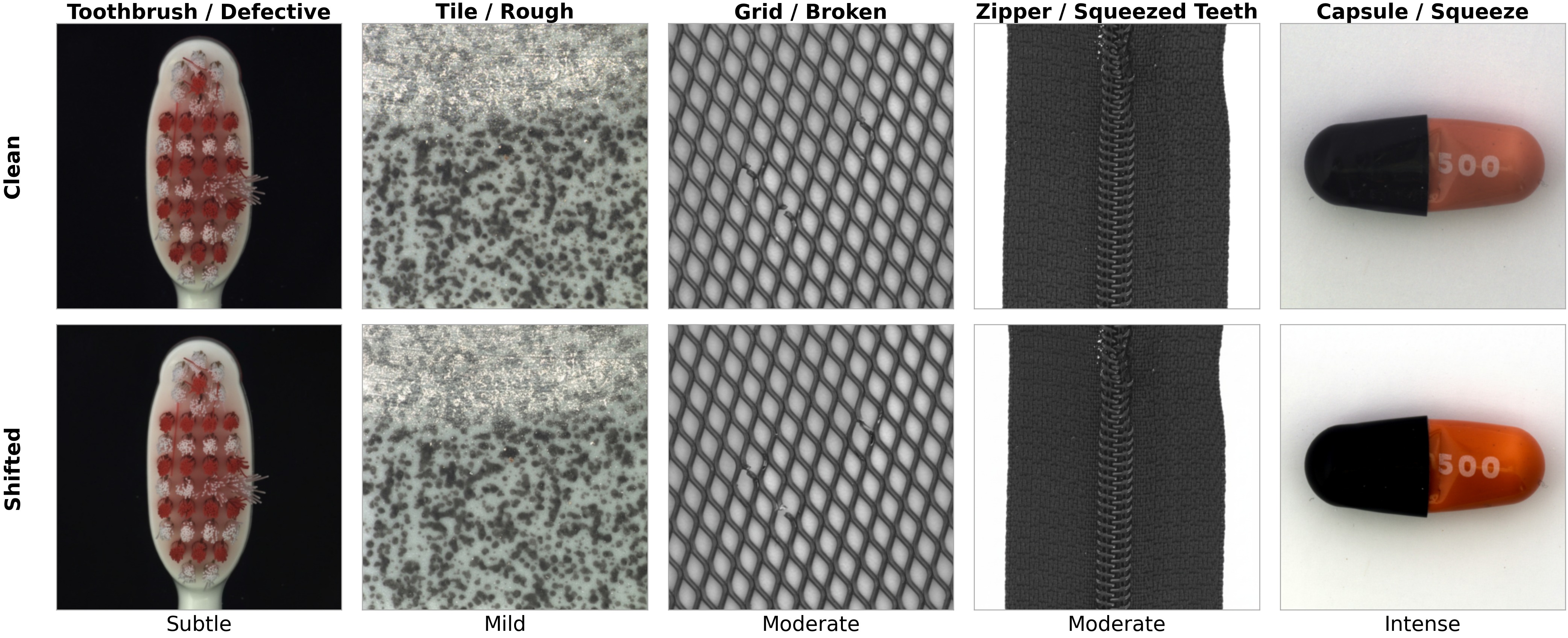}
\caption{\textbf{Contrast.} Five examples spanning different MVTec~AD categories and defect types, ordered by increasing severity. Top row: the clean image. Bottom row: the corresponding \shiftbench{} image; the severity level realized for each example is printed beneath its column. Examples shown: toothbrush (subtle), tile (mild), grid (moderate), zipper (moderate), capsule (intense).}
\label{fig:plate_contrast}
\end{figure*}

\begin{figure*}[t]
\centering
\includegraphics[width=\textwidth]{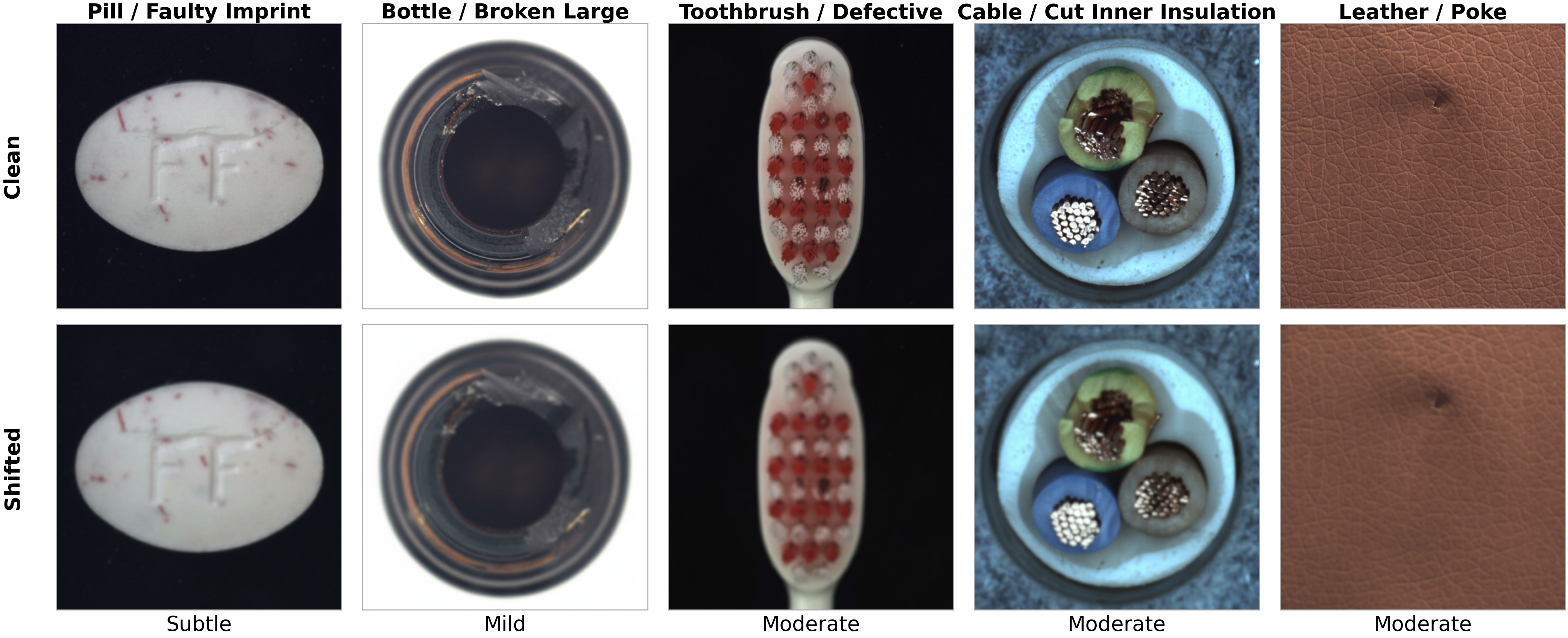}
\caption{\textbf{Defocus Blur.} Five examples spanning different MVTec~AD categories and defect types, ordered by increasing severity. Top row: the clean image. Bottom row: the corresponding \shiftbench{} image; the severity level realized for each example is printed beneath its column. Examples shown: pill (subtle), bottle (mild), toothbrush (moderate), cable (moderate), leather (moderate).}
\label{fig:plate_defocus_blur}
\end{figure*}

\begin{figure*}[t]
\centering
\includegraphics[width=\textwidth]{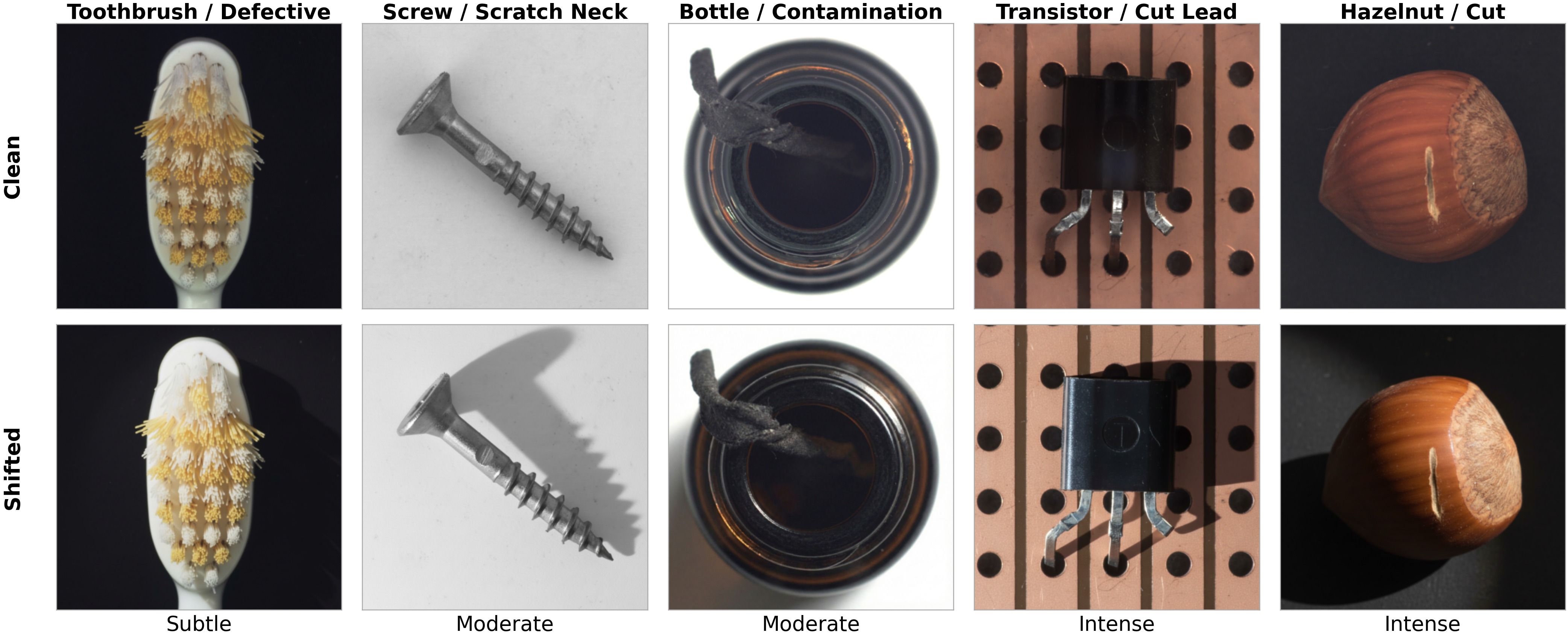}
\caption{\textbf{Directional Lighting.} Five examples spanning different MVTec~AD categories and defect types, ordered by increasing severity. Top row: the clean image. Bottom row: the corresponding \shiftbench{} image; the severity level realized for each example is printed beneath its column. Examples shown: toothbrush (subtle), screw (moderate), bottle (moderate), transistor (intense), hazelnut (intense).}
\label{fig:plate_directional_lighting}
\end{figure*}

\begin{figure*}[t]
\centering
\includegraphics[width=\textwidth]{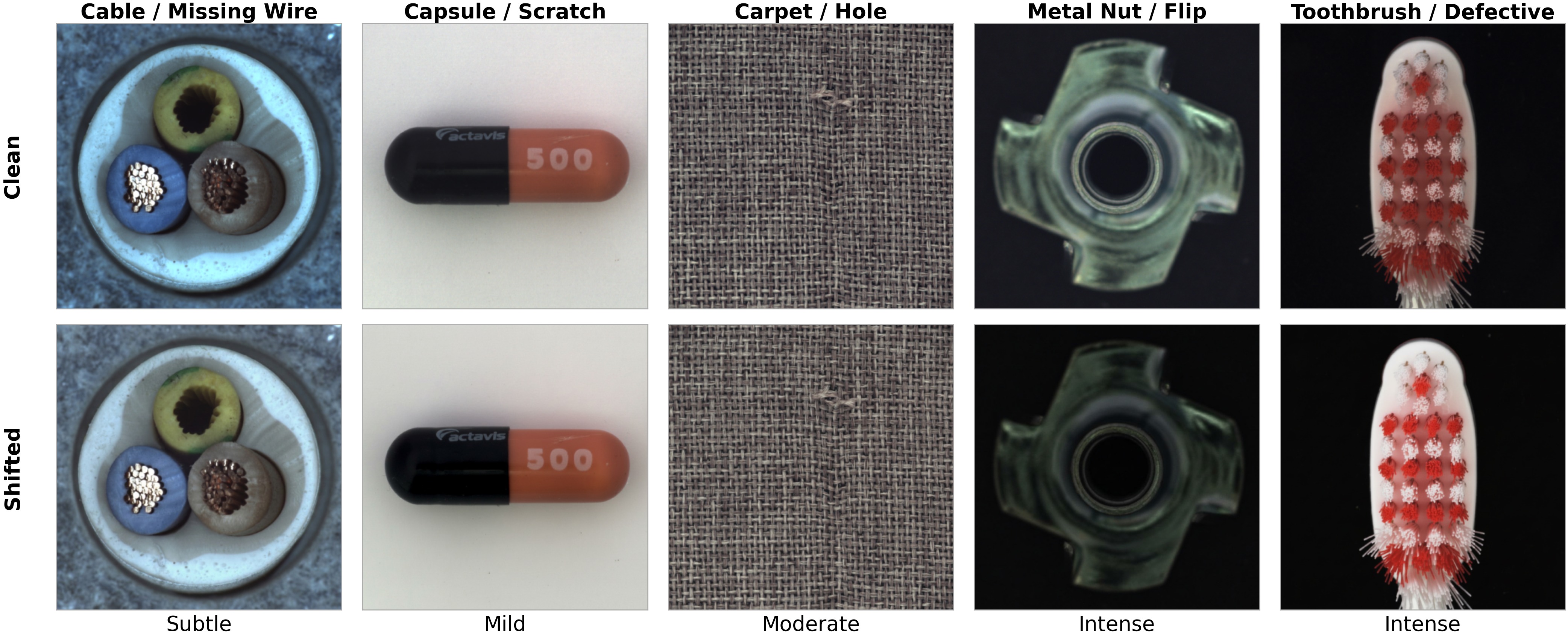}
\caption{\textbf{Gamma Correction.} Five examples spanning different MVTec~AD categories and defect types, ordered by increasing severity. Top row: the clean image. Bottom row: the corresponding \shiftbench{} image; the severity level realized for each example is printed beneath its column. Examples shown: cable (subtle), capsule (mild), carpet (moderate), metal nut (intense), toothbrush (intense).}
\label{fig:plate_gamma}
\end{figure*}

\begin{figure*}[t]
\centering
\includegraphics[width=\textwidth]{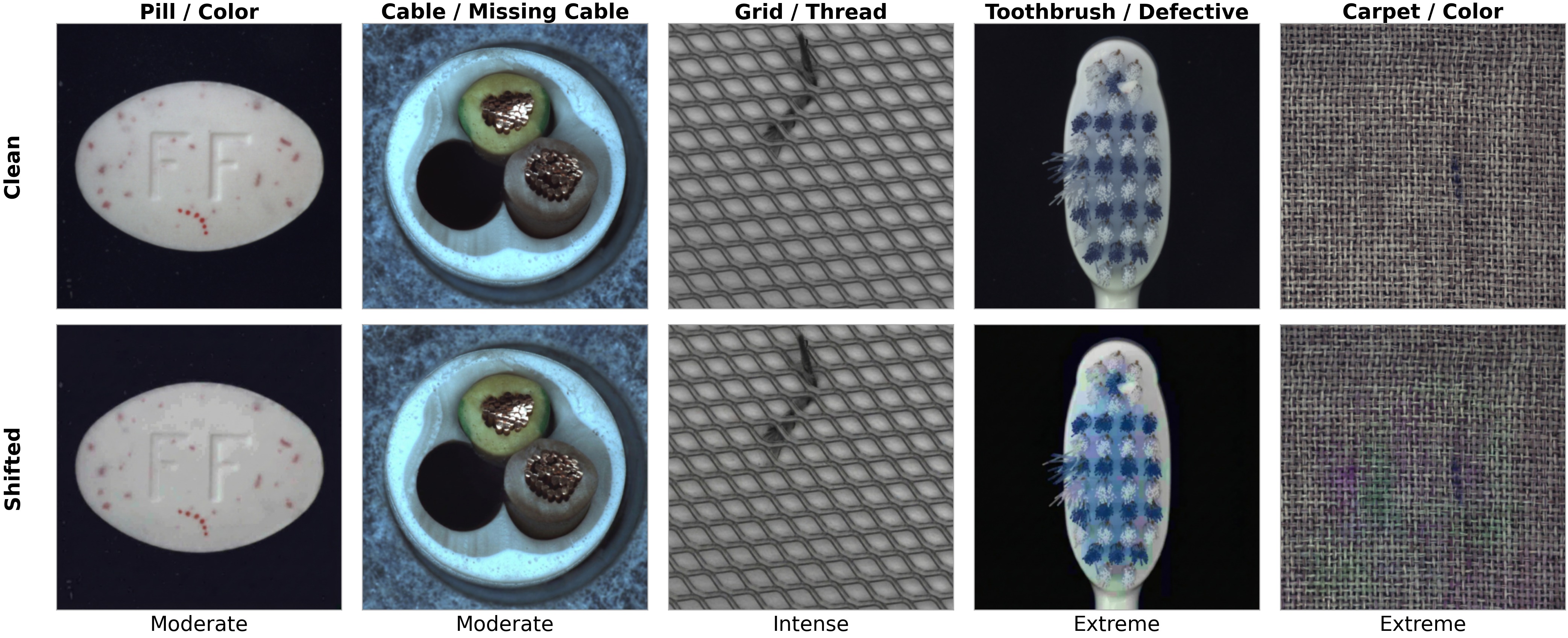}
\caption{\textbf{Image Compression.} Five examples spanning different MVTec~AD categories and defect types, ordered by increasing severity. Top row: the clean image. Bottom row: the corresponding \shiftbench{} image; the severity level realized for each example is printed beneath its column. Examples shown: pill (moderate), cable (moderate), grid (intense), toothbrush (extreme), carpet (extreme).}
\label{fig:plate_image_compression}
\end{figure*}

\begin{figure*}[t]
\centering
\includegraphics[width=\textwidth]{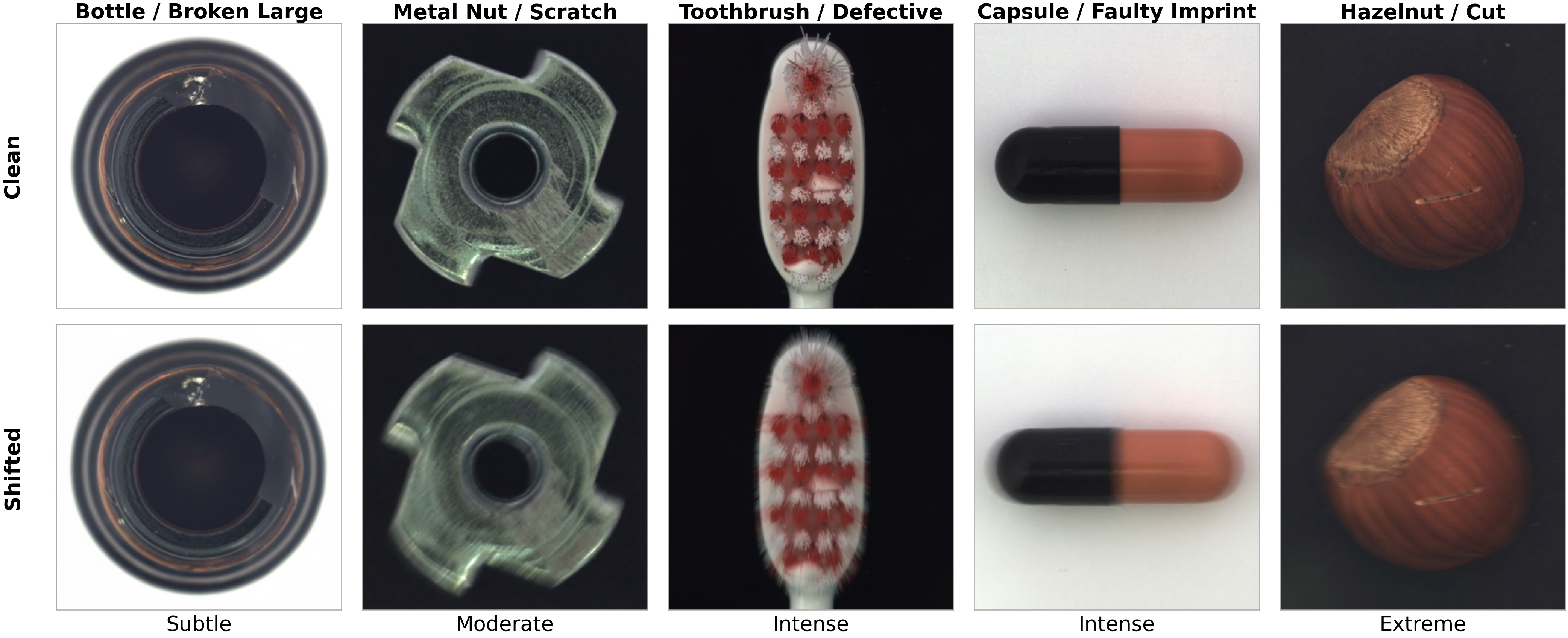}
\caption{\textbf{Motion Blur.} Five examples spanning different MVTec~AD categories and defect types, ordered by increasing severity. Top row: the clean image. Bottom row: the corresponding \shiftbench{} image; the severity level realized for each example is printed beneath its column. Examples shown: bottle (subtle), metal nut (moderate), toothbrush (intense), capsule (intense), hazelnut (extreme).}
\label{fig:plate_motion_blur}
\end{figure*}

\begin{figure*}[t]
\centering
\includegraphics[width=\textwidth]{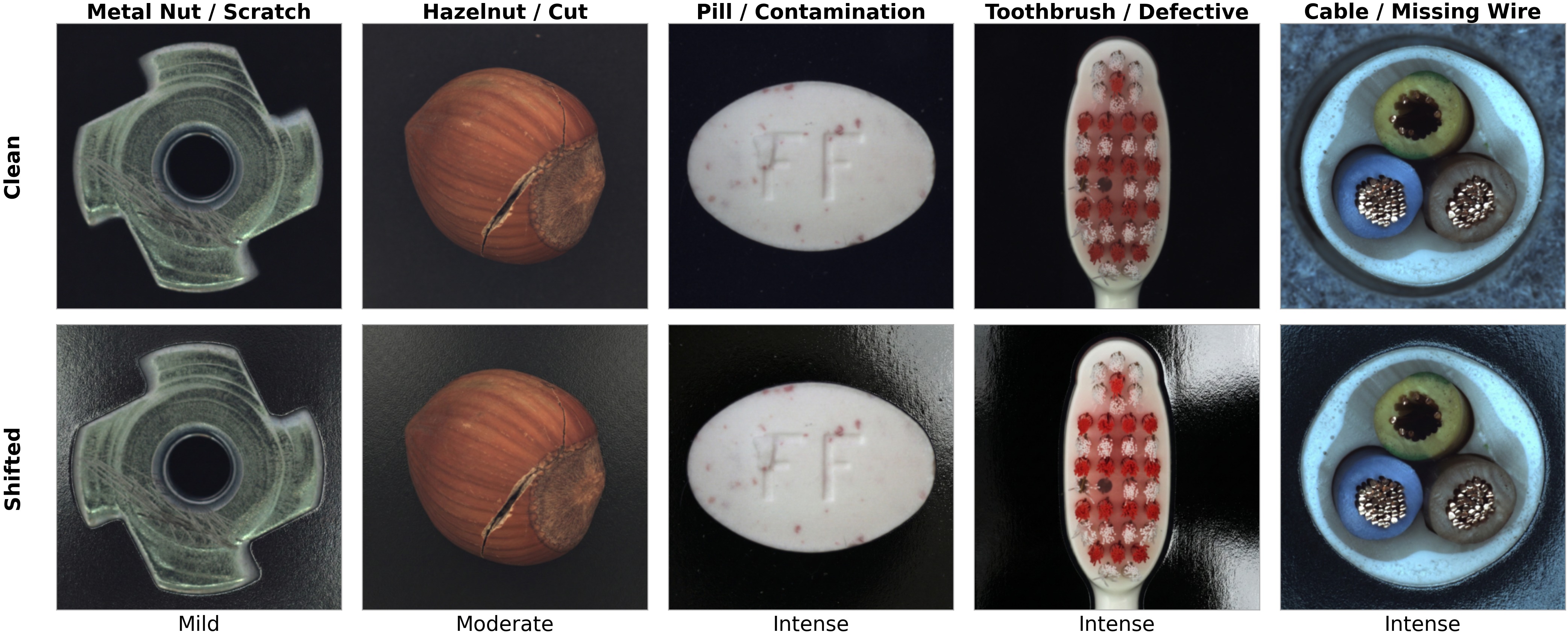}
\caption{\textbf{Packaging Print.} Five examples spanning different MVTec~AD categories and defect types, ordered by increasing severity. Top row: the clean image. Bottom row: the corresponding \shiftbench{} image; the severity level realized for each example is printed beneath its column. Examples shown: metal nut (mild), hazelnut (moderate), pill (intense), toothbrush (intense), cable (intense).}
\label{fig:plate_packaging_print}
\end{figure*}

\begin{figure*}[t]
\centering
\includegraphics[width=\textwidth]{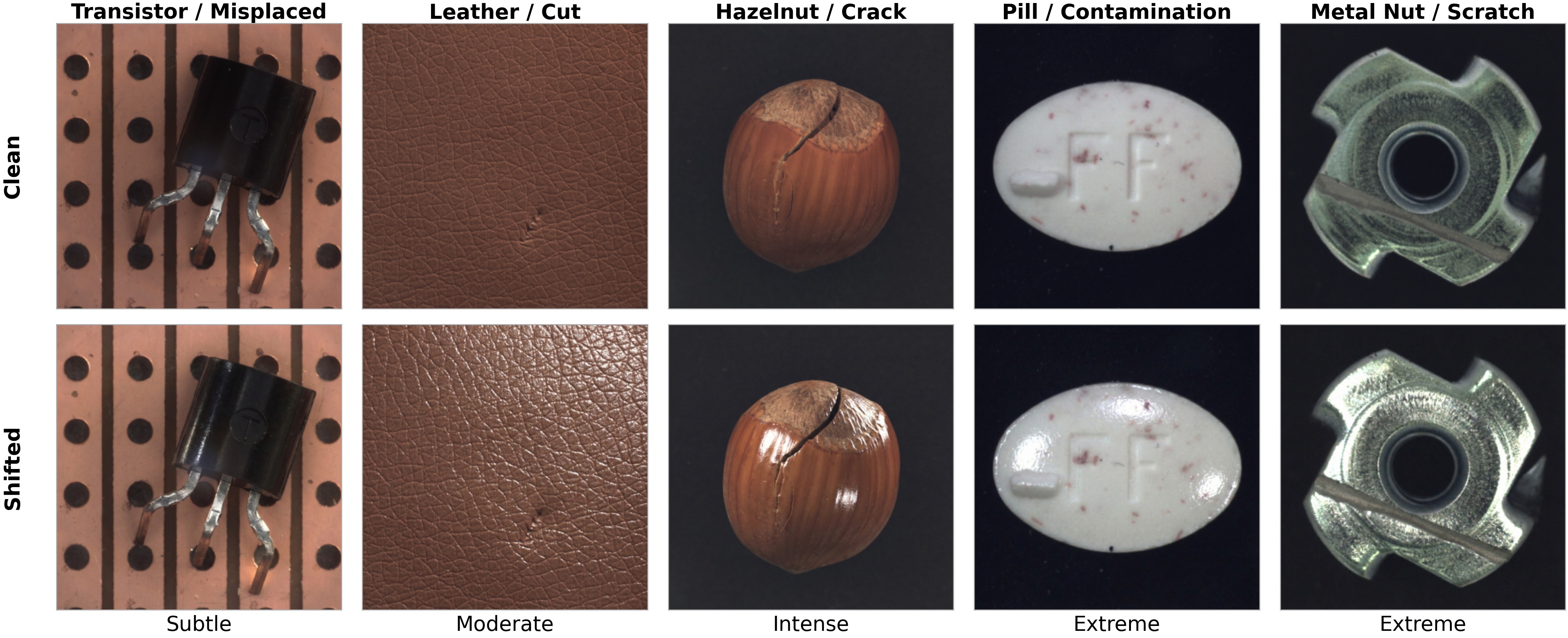}
\caption{\textbf{Specular Intensity.} Five examples spanning different MVTec~AD categories and defect types, ordered by increasing severity. Top row: the clean image. Bottom row: the corresponding \shiftbench{} image; the severity level realized for each example is printed beneath its column. Examples shown: transistor (subtle), leather (moderate), hazelnut (intense), pill (extreme), metal nut (extreme).}
\label{fig:plate_specular_intensity}
\end{figure*}

\begin{figure*}[t]
\centering
\includegraphics[width=\textwidth]{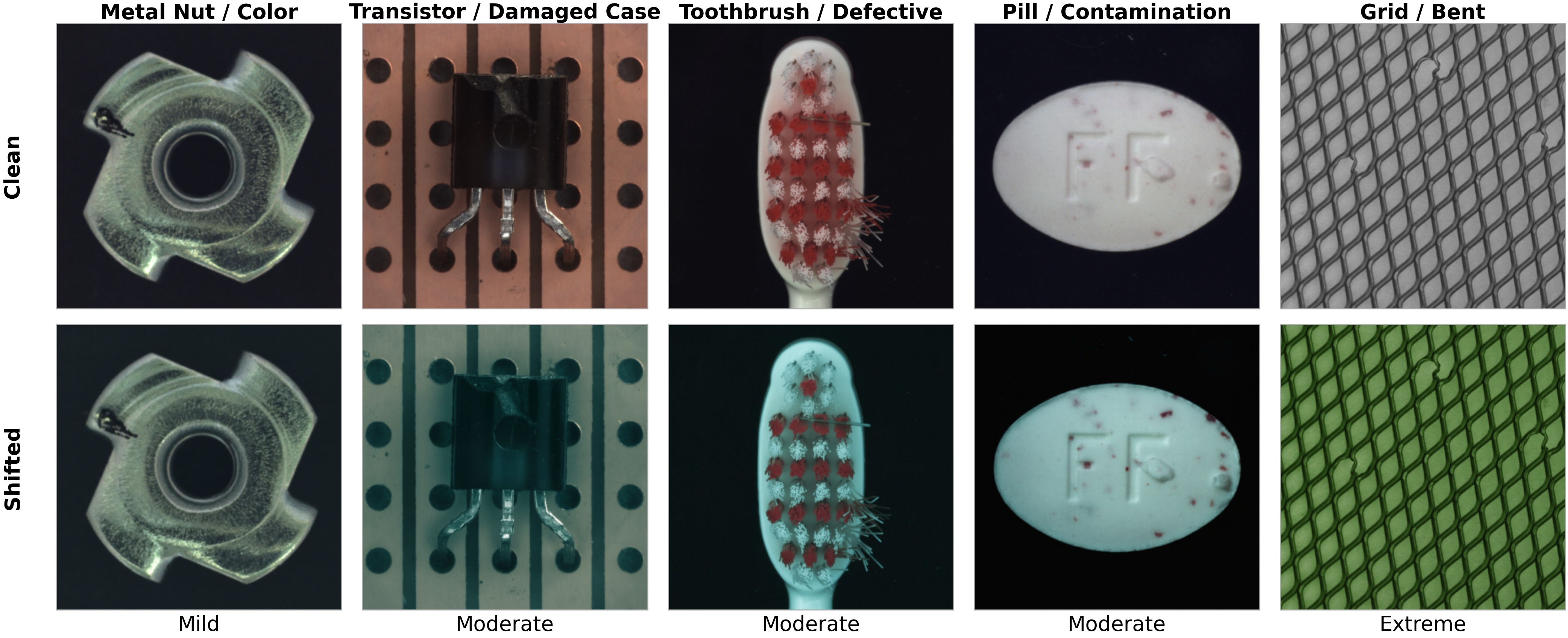}
\caption{\textbf{Tint Cast.} Five examples spanning different MVTec~AD categories and defect types, ordered by increasing severity. Top row: the clean image. Bottom row: the corresponding \shiftbench{} image; the severity level realized for each example is printed beneath its column. Examples shown: metal nut (mild), transistor (moderate), toothbrush (moderate), pill (moderate), grid (extreme).}
\label{fig:plate_tint_cast}
\end{figure*}

\begin{figure*}[t]
\centering
\includegraphics[width=\textwidth]{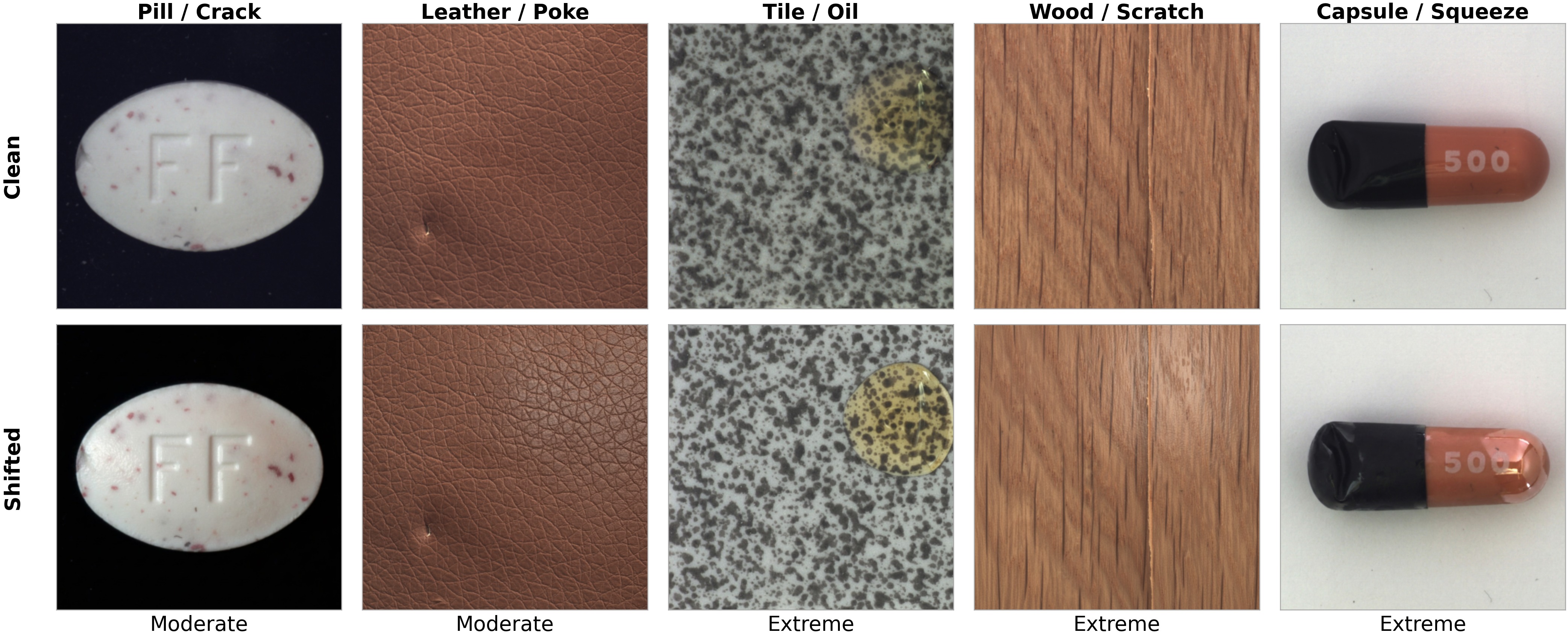}
\caption{\textbf{Varnish Appearance.} Five examples spanning different MVTec~AD categories and defect types, ordered by increasing severity. Top row: the clean image. Bottom row: the corresponding \shiftbench{} image; the severity level realized for each example is printed beneath its column. Examples shown: pill (moderate), leather (moderate), tile (extreme), wood (extreme), capsule (extreme).}
\label{fig:plate_varnish_appearance}
\end{figure*}

\begin{figure*}[t]
\centering
\includegraphics[width=\textwidth]{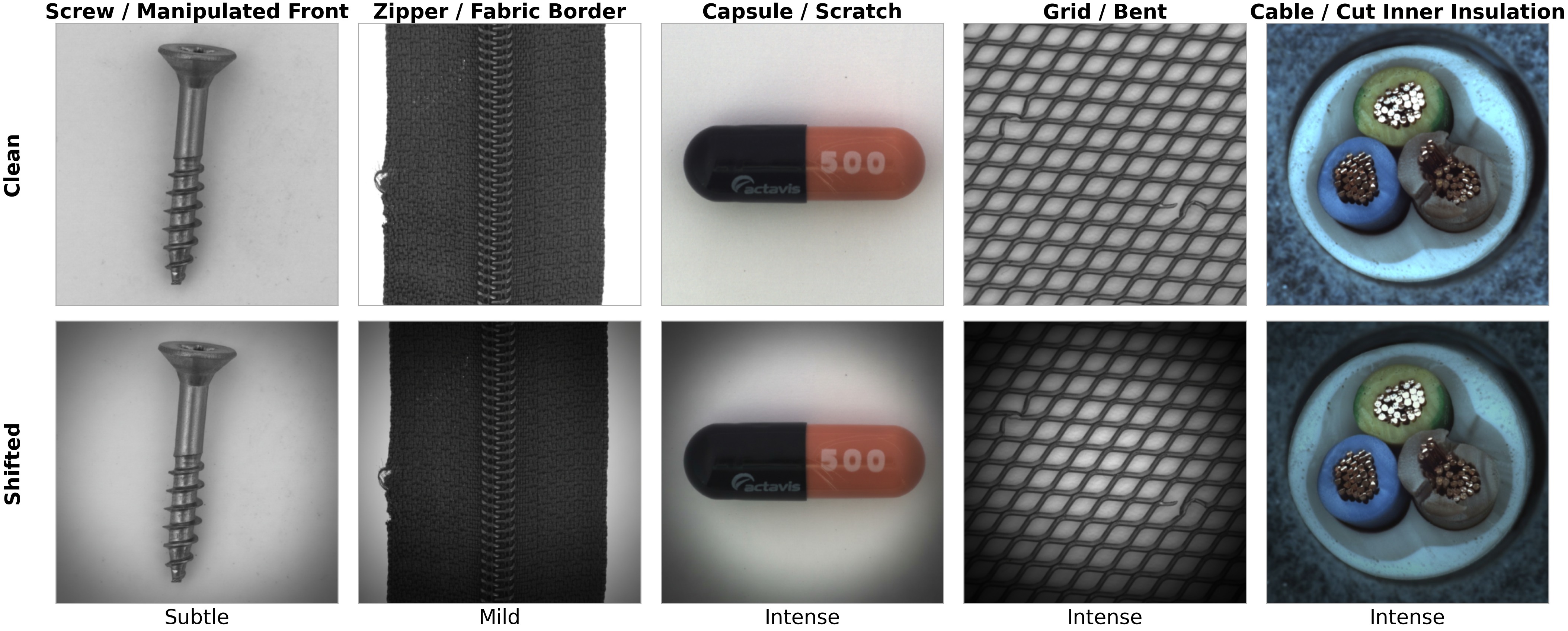}
\caption{\textbf{Vignetting.} Five examples spanning different MVTec~AD categories and defect types, ordered by increasing severity. Top row: the clean image. Bottom row: the corresponding \shiftbench{} image; the severity level realized for each example is printed beneath its column. Examples shown: screw (subtle), zipper (mild), capsule (intense), grid (intense), cable (intense).}
\label{fig:plate_vignetting}
\end{figure*}

This section presents one plate per shift type, Figures~\ref{fig:plate_additive_noise} to~\ref{fig:plate_vignetting}, each showing five examples drawn from different
MVTec~AD categories and different defect types. In every plate the top row is the original clean
image and the bottom row is the corresponding \shiftbench{} image, so that the effect of the shift
can be read column by column while object identity and defect structure are verified against the
row above. The severity level realized for each example is printed beneath its column.

\end{document}